%% file: main_arxiv.tex
\documentclass[11pt]{article}

\usepackage[final]{acl}

\usepackage{times}
\usepackage{latexsym}

\usepackage[T1]{fontenc}

\usepackage[utf8]{inputenc}

\usepackage{microtype}

\usepackage{inconsolata}

\usepackage{graphicx}
\usepackage{booktabs}
\usepackage{makecell}
\usepackage{amsmath,amssymb}
\usepackage[table]{xcolor}
\usepackage{enumitem}

\usepackage{tikz}
\usetikzlibrary{arrows.meta,shapes.geometric,calc,patterns,decorations.pathreplacing}
\usepackage[eulergreek]{sansmath}
\usepackage{pgfplots}\pgfplotsset{compat=1.17}

\newcommand{\sd}[1]{{\scriptsize$\pm$#1}}
\usepackage{adjustbox}

\title{Detecting Hallucinations on the Fly with Ensembles of Linear Probes}

\author{
 \textbf{Ryuhei Miyazato},
 \textbf{Shunsuke Kitada},
 \textbf{Satoshi Hara}
\\
 The University of Electro-Communications
\\
 \small{
   \textbf{Correspondence:} \href{satohara@uec.ac.jp}{satohara@uec.ac.jp}
 }
}

\begin{document}
\maketitle

\begin{abstract}
Automatically detecting hallucinations in large language models (LLMs) is essential for the reliability and safety of AI. Existing internal-representation-based detectors achieve strong accuracy but often require costly post-generation processing. We propose \textbf{FLEET}, a hallucination detection method that selectively ensembles linear probes trained on diverse internal representations and applies them on the fly during generation. By combining informative probes, FLEET achieves high detection accuracy without relying on large nonlinear classifiers. Crucially, FLEET exploits probe linearity to accumulate scalar scores during generation without storing high-dimensional activations, preserving the predictions of its offline counterpart.
Experiments across three benchmarks and three LLMs show that FLEET achieves detection accuracy comparable to that of substantially larger nonlinear detectors.
FLEET also enables early prediction of answer-level hallucinations using only a small fraction of each generated answer.
Across batch sizes ranging from 1 to 64, FLEET adds less than 1\% generation-time overhead on average, with negligible additional GPU memory usage.
These findings demonstrate that accurate hallucination detection can be achieved during LLM generation with negligible computational overhead.\footnote{The source code is available at \url{https://github.com/ryuhei-miyazato/FLEET}}
\end{abstract}

\section{Introduction}

\begin{figure}[t]
  \centering
  \includegraphics[width=\linewidth]{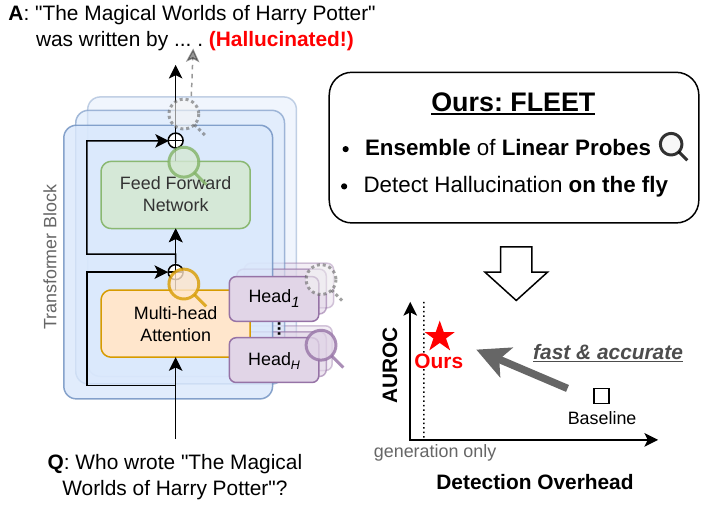}
  \caption{FLEET selectively ensembles informative linear probes from multiple internal states of an LLM and evaluates them on the fly during token generation. This design enables accurate hallucination detection with minimal computational overhead.}
  \label{fig:figure1}
\end{figure}

Large language models (LLMs) can produce hallucinations: text that is fluent and convincing, yet factually incorrect or inconsistent with the given context~\citep{wiseman-etal-2017-challenges, nakano2021webgpt, huang2025survey}. Detecting such hallucinations before they reach users is therefore important for building reliable and safe AI systems.

Among the various approaches to hallucination detection, internal-representation-based methods are particularly promising~\citep{azaria-mitchell-2023-internal, su-etal-2024-unsupervised, ijcai2025p929}. 
Prior work has shown that LLMs' internal representations contain signals indicative of hallucinations, enabling more accurate detection than methods relying solely on output-based uncertainty estimates.
However, many existing methods exploit these signals only after response generation. 
They often store high-dimensional activations across layers and tokens and process them using computationally expensive classifiers.
These operations introduce substantial time and memory overhead, limiting their practicality for online hallucination detection during LLM generation.

Accurate online hallucination detection presents two key challenges.
\textbf{First, computational efficiency}: a detector must minimize time and memory overhead and use operations that can be efficiently integrated into GPU-based generation. 
\textbf{Second, detection accuracy}: improving efficiency must not come at the expense of detection performance. 
Although lightweight detectors are attractive for online inference, their limited capacity may prevent them from fully exploiting the hallucination-related signals distributed across internal representations. 
Addressing both challenges requires a detector that is computationally lightweight yet capable of capturing diverse internal signals.

In this paper, we propose \textbf{FLEET} (\textbf{F}ast \textbf{L}inear \textbf{E}nsemble for \textbf{E}fficient Hallucination de\textbf{T}ection), a hallucination detection method to address these challenges by combining selective ensembling with streaming linear probe evaluation. 
\textbf{To minimize inference overhead}, FLEET exploits the linearity of the probes: scoring a mean-pooled representation is mathematically equivalent to averaging its token-level probe scores. FLEET therefore computes and accumulates scalar scores during generation, rather than retaining high-dimensional representations.
This produces the same predictions as offline detection while requiring only scalar scores for each selected probe.
\textbf{To maintain detection accuracy}, FLEET trains linear probes on diverse internal representations and selects an informative subset based on ensemble performance.
This allows FLEET to exploit complementary hallucination-related signals without relying on computationally expensive nonlinear classifiers.


We evaluated FLEET on three short-form factual QA benchmarks using three instruction-tuned LLMs across five training seeds. FLEET achieved detection accuracy comparable to or higher than that of the strongest nonlinear internal-representation-based baseline in seven of the nine model–dataset settings. We also evaluated early detection, where the goal is to predict whether the complete answer will contain a hallucination using only the tokens generated so far. FLEET outperformed existing internal-representation-based detectors even when only the first 10\% of each answer was available. Runtime experiments on two LLMs showed that FLEET added less than 1\% generation-time overhead on average, with negligible additional GPU memory usage. Our ablation studies showed that selectively ensembling complementary probes improves detection accuracy over individual probes and generally outperforms ensembling all probes.

Our contributions are summarized as follows:
\begin{itemize}[itemsep=0pt, topsep=2pt]
    \item We propose \textbf{FLEET}, a lightweight ensemble of
    linear probes that achieves competitive hallucination
    detection accuracy with substantially larger
    nonlinear detectors.

    \item We demonstrate that FLEET enables early
    prediction of answer-level hallucinations
    from partially generated answers.

    \item We introduce a prediction-preserving streaming
    formulation that requires only one scalar statistic
    per selected probe and incurs negligible inference
    overhead.
    
    \item We demonstrate that selectively ensembling
    complementary linear probes improves detection
    accuracy over individual probes and generally
    outperforms ensembling all probes.
\end{itemize}

\section{Related Work}
Existing hallucination detection methods can be categorized into output-based and internal-representation-based approaches~\citep{huang2025survey, alansari2026large}. Output-based methods include FActScore~\cite{min-etal-2023-factscore}, which verifies factual claims against external knowledge, and SelfCheckGPT~\cite{manakul-etal-2023-selfcheckgpt} and Semantic Entropy~\cite{Farquhar2024}, which assess consistency across multiple generations. While effective, these methods incur additional computational costs due to external verification or repeated generation. Other methods focus on the uncertainty of the output. They use token probabilities or predictive entropy~\citep{xiao-wang-2021-hallucination, malinin2021uncertainty}, or model self-evaluation, as in P(True)~\citep{kadavath2022language}. Although efficient, these methods generally achieve lower detection accuracy than other approaches.

Internal-representation-based methods instead exploit hallucination-related signals encoded in LLM activations. SAPLMA~\cite{azaria-mitchell-2023-internal} and MIND~\cite{su-etal-2024-unsupervised} use hidden-state representations, while MHAD~\cite{ijcai2025p929} combines information from multiple internal components through layer and neuron selection. These methods effectively leverage internal representations but incur additional inference and memory overhead due to high-dimensional features and nonlinear classifiers.

Recent studies have also explored lightweight probing and online detection. Semantic Entropy Probes~\cite{kossen2024semanticentropyprobesrobust} approximate semantic uncertainty directly from hidden states, avoiding repeated generation at inference time. Simple Factuality Probes~\cite{han-etal-2025-simple} demonstrate that lightweight probes can effectively assess factuality in long-form generation. \citet{obeso2025realtimedetectionhallucinatedentities} further develop real-time detection of hallucinated entities at the token level. These studies establish the effectiveness of lightweight probes and demonstrate the feasibility of low-cost hallucination detection. Building on this direction, FLEET focuses on combining complementary internal representations for answer-level hallucination detection while minimizing generation-time overhead. Specifically, FLEET selects a compact ensemble of linear probes and exploits their linearity to accumulate detection scores during generation, preserving the predictions of the corresponding post-hoc ensemble without storing high-dimensional representations.

\begin{figure*}[t]
  \centering
  \resizebox{\textwidth}{!}{\input{figure/fig2}}
  \caption{Overview of FLEET.
\textbf{(1)} A linear probe is trained on each internal representation (layer
output, attention block, attention heads, and ffn, pooled by the mean or the
last token), and a selected subset $S$ is combined by stacking.
\textbf{(2)} During generation, each selected probe maps every token's hidden
state to a scalar logit, which is pooled on the fly; the hidden state is
discarded, and $p = \sigma(g(\mathbf{s}))$ is obtained when generation ends.}
  \label{fig:fig_overview}
\end{figure*}
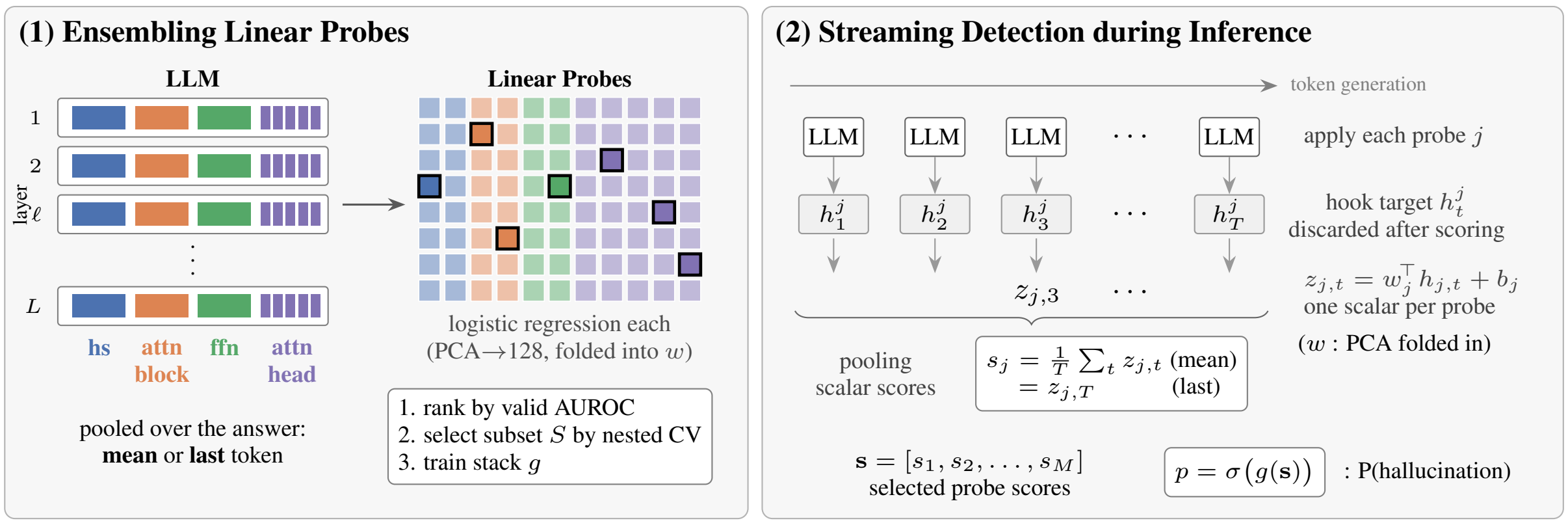

\section{FLEET}

\subsection{Overview}

FLEET is a hallucination detection method designed to achieve high detection accuracy with minimal overhead during LLM generation. As illustrated in Figure~\ref{fig:fig_overview}, FLEET is built on two key ideas.
First, FLEET combines lightweight linear probes trained on diverse internal representations to capture complementary hallucination-related signals. Rather than relying on a single representation or a computationally expensive classifier, FLEET selects a small subset of informative probes and combines their scores through an ensemble.
Second, FLEET exploits the linearity of probes to perform on-the-fly detection during generation without storing token-level representations. By computing and accumulating probe scores as tokens are generated, FLEET produces the same predictions as applying probes to pooled representations after generation.

\subsection{Ensembling Linear Probes}

FLEET combines linear probes trained on different internal representations to maintain detection accuracy while keeping individual detectors lightweight.

\paragraph{Diverse internal representations.}
We consider four types of internal representations at each transformer layer: the layer output (hs), the attention-block output (attn\_block), individual attention-head outputs (attn\_head), and the feed-forward network output (ffn). 
Each representation is summarized over the generated answer using either mean pooling or last-token pooling. These choices provide multiple views of the model's internal computation, allowing the ensemble to exploit signals that may not be captured by a single probe.

For an LLM with $L$ layers and $H$ attention heads per layer, this produces $N=2L(3+H)$ candidate probes. Each probe $j$ is a linear classifier that maps a pooled representation $\bar h_j$ to a hallucination score:
\begin{equation}
s_j = w_j^\top \bar h_j + b_j .
\end{equation}

\paragraph{Probe selection and ensemble.}
Using all candidate probes would increase inference cost and introduce potentially redundant signals. FLEET therefore selects a subset $S$ based on validation performance, balancing detection accuracy against the number of probes. The selected probe scores are combined through a stacking classifier:
\begin{equation}
g(\mathbf{s}) = \sum_{j\in S}\alpha_j s_j+\beta,
\end{equation}
where $\mathbf{s}=(s_j)_{j\in S}$ contains the scores of the selected probes. The hallucination probability is given by $\sigma(g(\mathbf{s}))$, where $\sigma$ denotes the sigmoid function.
This design allows FLEET to improve detection accuracy by combining complementary internal signals while retaining the low computational cost of linear classifiers.

\subsection{Streaming Detection during Inference}
A key advantage of linear probes is that their scores can be computed incrementally without changing the final prediction. For a mean-pooled representation, linearity gives
\begin{equation}
\begin{aligned}
w_j^\top\left(\frac{1}{T}\sum_{t=1}^{T}h_{j,t}\right)+b_j
&=\frac{1}{T}\sum_{t=1}^{T}
\left(w_j^\top h_{j,t}+b_j\right),
\end{aligned}
\end{equation}
where $h_{j,t}$ is the internal representation used by probe $j$ at generation step $t$, and $T$ is the answer length. Thus, scoring the mean-pooled representation is equivalent to averaging the token-level probe scores.

FLEET exploits this equivalence by evaluating each selected probe as tokens are generated:
\begin{equation}
z_{j,t}=w_j^\top h_{j,t}+b_j.
\end{equation}
Instead of retaining $h_{j,t}$, FLEET maintains a scalar running statistic for each probe. After generating $T$ tokens, the score is obtained as
\begin{equation}
s_j=
\begin{cases}
\displaystyle\frac{1}{T}\sum_{t=1}^{T}z_{j,t},
& \text{mean pooling},\\[6pt]
z_{j,T},
& \text{last-token pooling}.
\end{cases}
\end{equation}

The resulting scores are passed to the trained stacking classifier to obtain the final prediction:
\begin{equation}
p=\sigma\left(\sum_{j\in S}\alpha_j s_j+\beta\right).
\end{equation}
Because both the individual probes and the stacking classifier operate on logits through affine transformations, streaming score accumulation is mathematically equivalent to evaluating the same ensemble on pooled representations after generation. Sigmoid is applied only after the scores have been aggregated, preserving this equivalence.

FLEET therefore requires neither an additional forward pass nor storage of token-level representations for detection. Its persistent detection state consists only of one scalar statistic per selected probe, independent of the generated answer length.

\subsection{Training and Implementation Details}

\paragraph{Probe training.}
Each candidate probe is trained using logistic regression with L2 regularization and class-balanced weights. Input representations are standardized using statistics computed on the training split. For full-width representations (hs, attn\_block, and ffn), we additionally apply centering and principal component analysis (PCA), retaining the top 128 components. This dimensionality reduction improves the detection accuracy of individual probes, as demonstrated in Appendix~\ref{app:pca}. These transformations are fitted independently for each probe using the training split. 

Since standardization and PCA are affine transformations, they can be absorbed into the probe parameters after training. Consequently, each trained probe computes its score using a single inner product plus bias at inference time, without explicitly performing standardization or PCA.

\paragraph{Ensemble selection.}
We construct candidate probe subsets using four strategies: selecting the top-$k$ probes by area under the receiver operating characteristic curve (AUROC); selecting top-ranked probes while excluding those whose scores have absolute correlation $|r|\geq 0.95$ with an already selected probe; forward greedy selection based on the AUROC of averaged scores; and selecting the best probe from each representation type. We consider $k \in \{1, 2, 4, 8, 16, 32, 48, 64, 96\}$.

Candidate subsets are evaluated using averaging, majority voting, logistic regression, and gradient boosting as combination methods. We use stratified 5-fold cross-validation repeated five times, rerunning subset selection within the training portion of each fold to prevent data leakage. Among candidates with AUROC close to the best, we prefer the candidate with the fewest probes. Appendix~\ref{app:selection} details the selection procedure and adopted configurations.

The selected probe scores are combined using a class-balanced logistic regression stacking classifier fitted on the validation split. Before stacking, probe scores are standardized, and the transformation is absorbed into the stacking coefficients. We tune regularization via 5-fold cross-validation.

\paragraph{GPU implementation.}
During generation, FLEET registers hooks only for the internal representations required by the selected probes. Probes operating on representations of the same type and width are evaluated using batched matrix products. Token-level scores are accumulated directly on the GPU, avoiding transfers to the CPU until generation is complete. The underlying decoding procedure remains unchanged.

\section{Experiments}
\label{sec:experiments}
We investigate four questions: (i) whether lightweight linear-probe ensembles can match or outperform larger nonlinear detectors; (ii) whether FLEET can predict answer-level hallucinations early in generation using only partially generated answers; (iii) whether selecting probes is more effective than using a single probe or ensembling all probes; and (iv) whether the linear structure enables prediction-preserving streaming detection with negligible computational overhead. We additionally examine cross-dataset transfer.

\subsection{Experimental Settings}
We formulate hallucination detection as binary classification of answers generated for short-form open-domain QA questions.
Specifically, we use the LLM's internal representations to predict whether a generated answer contains hallucinations.


\paragraph{Models.}
We conduct experiments using three widely used instruction-tuned LLMs: 
Llama-3.1-8B-Instruct\footnote{\href{https://huggingface.co/meta-llama/Llama-3.1-8B-Instruct}{hf.co/meta-llama/Llama-3.1-8B-Instruct}}, 
Mistral-7B-Instruct-v0.3\footnote{\href{https://huggingface.co/mistralai/Mistral-7B-Instruct-v0.3}{hf.co/mistralai/Mistral-7B-Instruct-v0.3}}, and 
Qwen2.5-7B-Instruct\footnote{\href{https://huggingface.co/Qwen/Qwen2.5-7B-Instruct}{hf.co/Qwen/Qwen2.5-7B-Instruct}}.
These models are standard dense LLMs, rather than mixture-of-experts (MoE) architectures or models specifically optimized for reasoning. Detailed model specifications are provided in Appendix~\ref{app:model_details}.
We additionally evaluate Qwen2.5-32B-Instruct on PreciseWikiQA under the same protocol to examine generalization to a larger model (Appendix~\ref{app:scale}).

\paragraph{Datasets.}
We utilize PreciseWikiQA from HalluLens~\cite{bang-etal-2025-hallulens, siu2026steeringsafety}, a QA-based benchmark designed for hallucination evaluation, together with two widely used open-domain factual QA datasets, TriviaQA~\cite{joshi-etal-2017-triviaqa} and PopQA~\cite{mallen-etal-2023-trust}. Further details of each dataset are provided in Appendix~\ref{app:datasets_details}.

\input{table/table_main_fivetimes}

\paragraph{Baselines.}
We compare FLEET with three internal-representation-based methods: SAPLMA~\cite{azaria-mitchell-2023-internal}, MIND~\cite{su-etal-2024-unsupervised}, and MHAD~\cite{ijcai2025p929}. This comparison allows us to assess the accuracy and inference cost of FLEET against detectors with different representation choices and classifier architectures.
SAPLMA applies a three-layer MLP to a last-token hidden state from a selected layer; MIND uses a four-layer MLP on aggregated hidden states; and MHAD selects features from multiple internal components before applying a four-layer MLP.
We use official implementations for SAPLMA and MIND, and re-implement MHAD because its code is not publicly available.
All internal-representation-based detectors use the same training split and labels as FLEET, and layer or representation choices are made using validation data.
We additionally compare with uncertainty-based methods using token log-probability, predictive entropy, top-1 probability, and P(True)~\cite{kadavath2022language}.
Further baseline details are given in Appendix~\ref{app:baselines}.

\paragraph{Evaluation protocol.}
For each dataset, we use 4,000 training, 1,000 validation, and 5,000 test questions.
Answers are generated using greedy decoding with a maximum of 256 new tokens.
We exclude refusals from evaluation and classify the remaining answers as either correct or hallucinated.
We report the area under the receiver operating characteristic curve (AUROC), treating hallucinated answers as the positive class.
For the main comparison, we report the mean and standard deviation over five training seeds with fixed data splits and generated answers.
The remaining analyses (early detection, ablations, runtime, and cross-dataset transfer) use the detectors of a single run (training seed 0), so their values can differ slightly from the means in Table~\ref{tab:table_main_fivetimes}.
Further details on labeling and refusal handling are provided in Appendix~\ref{app:datasets_details}.

\subsection{Detection Accuracy}
\label{sec:exp_accuracy}

\paragraph{Lightweight linear probes versus nonlinear detectors.}
FLEET outperforms SAPLMA and MIND in all nine settings and matches or exceeds MHAD, the strongest baseline, in seven (Table~\ref{tab:table_main_fivetimes}), achieving an average AUROC of 0.845.
Its difference from MHAD ranges from $-0.009$ to $+0.012$, while its improvements over SAPLMA and MIND range from 0.010--0.047 and 0.006--0.048, respectively.
The internal-representation-based methods also generally outperform uncertainty-based detectors.
Compared with the strongest uncertainty baseline in each setting, FLEET improves AUROC by 0.06--0.19 on PopQA and 0.08--0.16 on TriviaQA.
A smaller difference occurs for Llama-3.1-8B on PreciseWikiQA (0.789 versus 0.768 for maximum entropy).
We believe this may be related to the model abstaining on approximately 80\% of questions, leaving a relatively easy subset for evaluation.
These results show that an ensemble of lightweight linear probes can achieve detection performance comparable to or better than substantially larger nonlinear detectors.

\begin{figure*}[t]
  \centering
  \includegraphics[width=\textwidth]{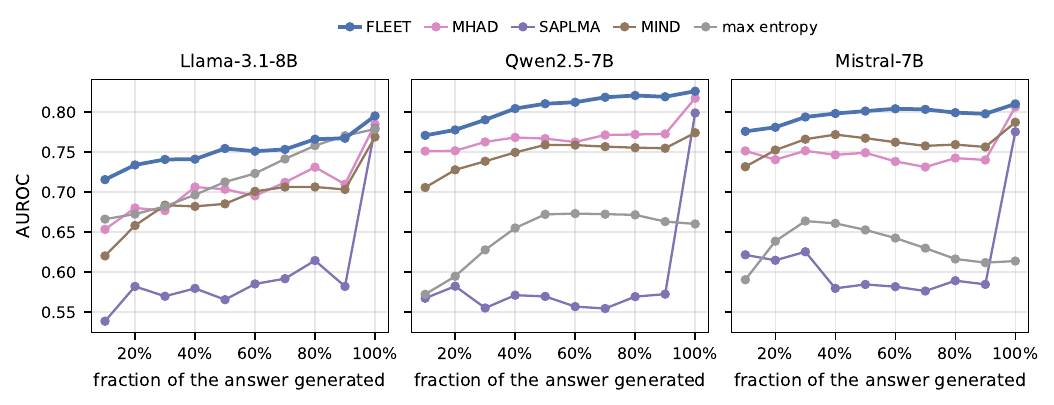}
  \caption{AUROC when each method judges the answer from its first part, as a function of the fraction of the answer generated, on PreciseWikiQA. Every method scores the prefix as if generation had stopped there, against the label of the complete answer. Prefix scores are recomputed by feeding the stored answers to the model token by token, so the rightmost point can differ slightly from Table~\ref{tab:table_main_fivetimes} (by up to 0.02 AUROC); the ranking of the methods is unchanged.}
  \label{fig:early}
\end{figure*}

\paragraph{Detection during generation.}
Because FLEET maintains a running score per selected probe, it can be queried at any generation step with minimal additional computation. We therefore evaluate every method on partial answers: each test answer is truncated to a given fraction of its length, and each method scores the prefix as if generation had stopped there, against the label of the complete answer (Figure~\ref{fig:early}). 

FLEET is the most accurate at every stage for all three models, except at 90\% for Llama-3.1-8B, where maximum entropy is marginally higher (0.770 vs.\ 0.767). For Qwen2.5-7B, its AUROC is 0.771 with 10\% of the answer generated and 0.790 with 30\%, exceeding the complete-answer AUROC of MIND (0.774) and reaching 96\% of its own final AUROC; it reaches 99\% at 70\%, whereas the other internal-state detectors reach that level only when the answer is complete.

Detectors that read only the last token, such as SAPLMA, stay close to chance (0.54--0.63 across models) until the answer is complete, because their classifiers are trained on the final token of complete answers. FLEET's mean-pooled probes do not have this limitation, since the mean over a prefix is the same kind of quantity as the mean over the full answer. These results indicate that FLEET can flag a likely hallucination before the answer is complete, although we evaluate answer-level prediction and not the interruption of generation itself.

\subsection{Selective Probe Ensembling}
\label{sec:exp_selection}

We examine the benefit of ensembling and probe selection, site-wise complementarity, the composition of selected probes, and the effect of PCA.
Unless otherwise noted, the main figures illustrate PreciseWikiQA with Qwen2.5-7B; additional results are given in Appendix~\ref{app:ablation}.

\begin{figure}[t]
  \centering
  \includegraphics[width=\linewidth]{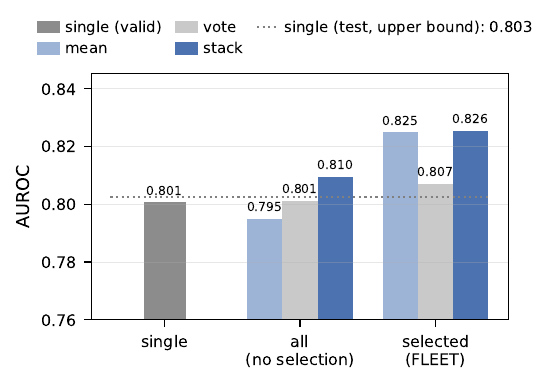}
  \caption{Effect of detector selection and ensembling on PreciseWikiQA with Qwen2.5-7B. Selected ensembles outperform single detectors and ensembles without detector selection. The dotted line indicates the best single detector selected on the test set (oracle).}
  \label{fig:fig_ensemble_main}
\end{figure}

\begin{figure}[t]
  \centering
  \includegraphics[width=\linewidth]{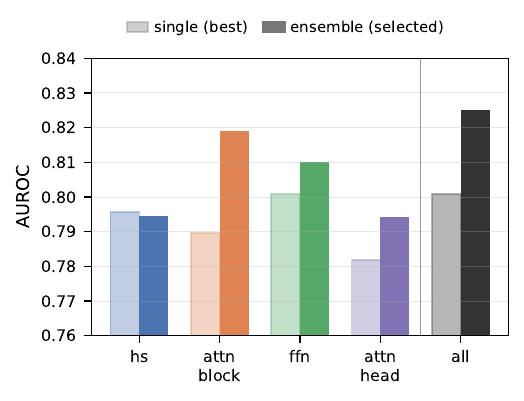}
  \caption{Effect of site-wise probe ensembling on PreciseWikiQA with Qwen2.5-7B. Improvements are especially pronounced for attention-derived representations.}
  \label{fig:fig_sites_main}
\end{figure}

\begin{figure*}[t]
  \centering
  \includegraphics[width=\linewidth]{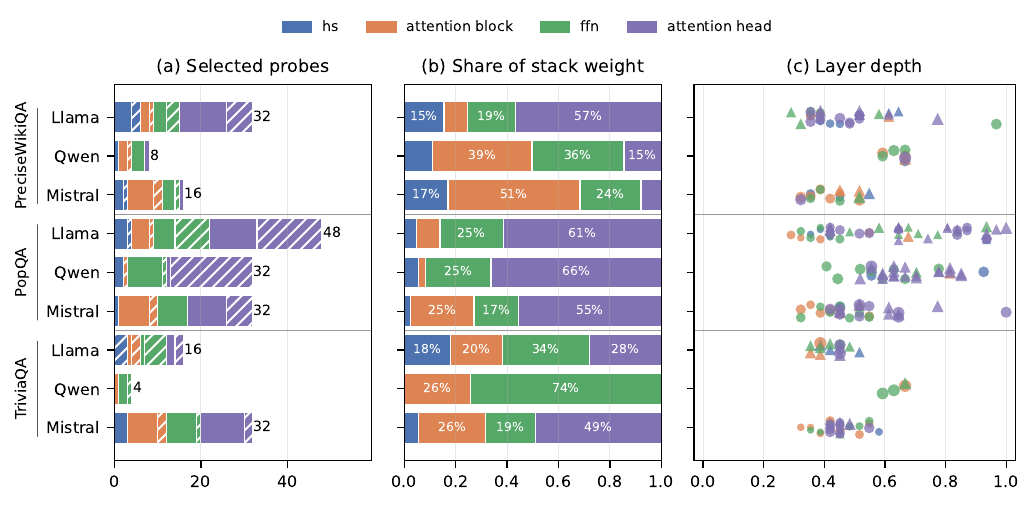}
  \caption{Probes selected by FLEET for each dataset and model. (a) Number of selected probes by representation type; hatched bars are probes on the last token, solid bars on the token mean. (b) Share of the absolute stacking weight assigned to each representation type. (c) Relative depth of the layer each probe reads (0: first layer, 1: last layer); marker size indicates the stacking weight, and triangles indicate last-token probes.}
  \label{fig:fig_ensemble_composition}
\end{figure*}

\paragraph{Ensembling versus single probes.}
Combining selected probes consistently improves detection accuracy over a single probe.
As shown in Figure~\ref{fig:fig_ensemble_main}, the selected stacking ensemble achieves an AUROC of 0.826 versus 0.801 for the best validation-selected single probe.
It also exceeds the test-selected oracle single-probe AUROC of 0.803, indicating that the gain is not simply due to selecting a better individual probe.
The selected ensemble outperforms the best validation-selected single probe in all nine settings (Appendix~\ref{app:ensemble_effectiveness} Figure~\ref{fig:fig_ensemble_appendix}).

\paragraph{Why probe selection matters.}
Ensembling more probes is not necessarily better.
Averaging all probes without selection yields an AUROC of 0.795, below the best validation-selected single probe.
Stacking all probes improves this to 0.810 but falls short of stacking the selected subset (0.826).
On the selected subset, stacking and averaging perform similarly (0.826 and 0.825), whereas majority voting is less effective (0.807).
These results are consistent with weaker probes diluting informative signals when combined indiscriminately; probe selection matters more than combiner complexity.
Additional ablations show that FLEET consistently outperforms randomly selected ensembles of the same size and that replacing linear classifiers with more complex nonlinear classifiers does not improve detection accuracy on the selected representations (Appendix~\ref{app:selection_ablation}).

\paragraph{Site-wise complementarity.}
The benefit of ensembling differs across representation sites (Figure~\ref{fig:fig_sites_main}).
Ensembling substantially improves attention-block and attention-head probes, whereas the gains are smaller for ffn probes and negligible for layer-output probes.
This pattern suggests that different attention-derived representations provide complementary signals relevant to hallucination detection.
The remaining model--dataset results are provided in Appendix Figure~\ref{fig:fig_sites_appendix}.

\paragraph{Which probes are selected?}
Ensemble composition varies substantially across models and datasets (Figure~\ref{fig:fig_ensemble_composition}).
Attention-derived representations often account for substantial fractions of the selected probes and absolute stacking weights, while layer outputs generally contribute less.
For example, attention heads account for 57\% and 61\% of the absolute stacking weight for PreciseWikiQA/Llama and PopQA/Llama, respectively; attention blocks or ffn representations dominate in several other settings.
Selected probes are concentrated primarily in intermediate layers, sometimes extending into later layers, while early-layer probes are rarely selected.
These results support selecting probes across diverse sites and layers rather than fixing a representation type in advance.


\subsection{Prediction-Preserving Streaming and Efficiency}
\label{sec:exp_streaming}
We next test whether FLEET can retain the accuracy of its offline counterpart while reducing the computational cost of detection during generation.

\begin{figure}[t]
  \centering
  \includegraphics[width=\linewidth]{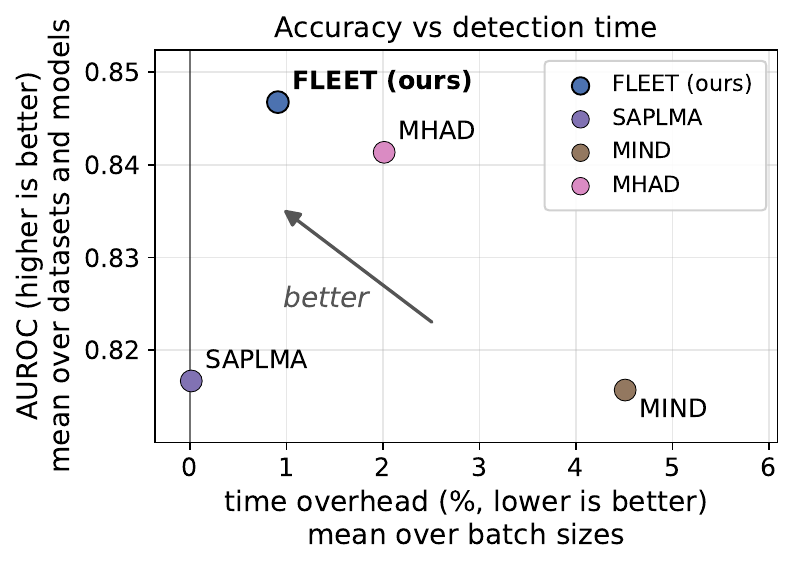}
  \caption{Detection accuracy and inference overhead. AUROC is averaged across nine settings (training seed 0); detection overhead is measured on Qwen2.5-7B using PreciseWikiQA prompts. FLEET combines higher detection accuracy with low generation-time overhead.}
  \label{fig:fig_tradeoff}
\end{figure}

\begin{figure*}[t]
  \centering
  \includegraphics[width=\linewidth]{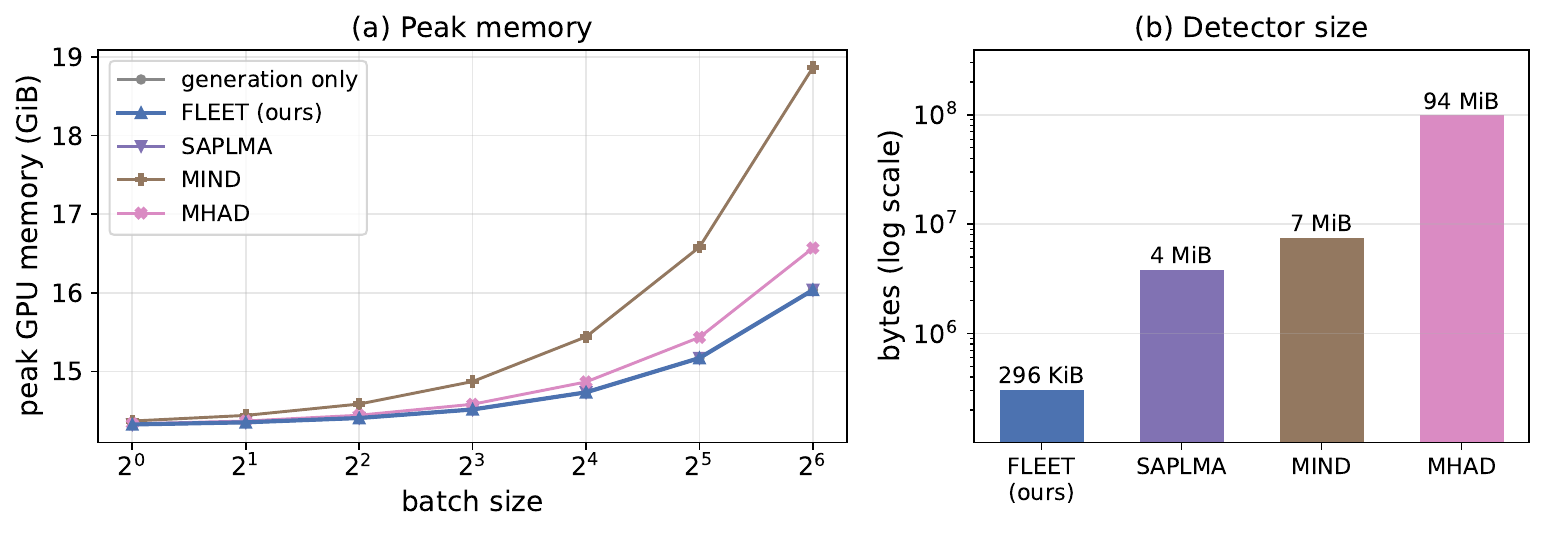}
    \caption{Peak GPU memory consumption and detector size on Qwen2.5-7B. (a) Peak GPU memory across batch sizes from 1 to 64. The memory overhead of MIND and MHAD increases with batch size, whereas FLEET maintains nearly identical peak memory usage to generation alone. (b) Detector size on a logarithmic scale. FLEET requires only 296\,KiB, approximately 13--330 times smaller than the MLP-based baselines.}
  \label{fig:fig_memory_size}
\end{figure*}

\paragraph{Runtime overhead.}
We measure inference cost on Qwen2.5-7B using 128 PreciseWikiQA prompts, generating exactly 256 tokens per answer with batch sizes ranging from 1 to 64.
To give the baselines a favorable setting, we also implement them with forward hooks that collect the required representations during generation, allowing their classifiers to be applied after generation without an additional forward pass.

Figure~\ref{fig:fig_tradeoff} compares average AUROC with the measured detection overhead.
FLEET adds 0.9\% to generation time on average, and less than 1\% at batch sizes of four or more.
By comparison, MHAD and MIND add 2.0\% and 4.5\%, respectively.
SAPLMA incurs almost no detection-time overhead but has approximately 0.03 lower average AUROC than FLEET.
Additional runtime measurements on Llama-3.1-8B and the one-time setup costs of FLEET are reported in Appendix~\ref{app:efficiency}.

\input{table/table_cross_main}

\paragraph{GPU memory and detector size.}
Figure~\ref{fig:fig_memory_size} compares peak GPU memory and detector size.
FLEET's peak memory usage is indistinguishable from generation alone across tested batch sizes, consistent with retaining scalar statistics rather than high-dimensional features.
At batch size 64, MHAD and MIND use an additional 0.5\,GiB and 2.9\,GiB, respectively, relative to generation alone.
Even with streaming aggregation, these methods must retain vector-valued features across the representation sites they use, whereas FLEET retains only scalars.
The FLEET detector occupies 296\,KiB, approximately 13--330 times smaller than the MLP-based detectors of SAPLMA (3.7\,MiB), MIND (7.2\,MiB), and MHAD (94\,MiB).
FLEET thus preserves offline predictions with negligible runtime and memory overhead.

\subsection{Cross Dataset Transfer}
\label{sec:exp_cross}
We additionally examine cross-dataset transfer without retraining or additional validation on the target dataset.
Table~\ref{tab:table_cross_main} reports the results for Qwen2.5-7B evaluated on PreciseWikiQA.
The in-dataset (ID) setting uses detectors trained on PreciseWikiQA, whereas cross-dataset (CD) AUROC averages the performance of detectors separately trained on PopQA and TriviaQA; $\Delta$ denotes CD $-$ ID.
Results for the other models and target datasets are reported in Table~\ref{tab:table_cross_appendix}.
FLEET achieves the highest CD AUROC averaged over the three test sets for
every model (Appendix~\ref{app:cross_dataset_transfer}), although not in every individual setting.
However, its reduction from ID to CD performance is comparable to that of MHAD, rather than consistently smaller.
Thus, the transfer results support strong absolute performance after dataset shift, but do not establish improved resistance to the shift itself.

We further examine how ensembling affects cross-dataset transfer within each representation type.
Consistent with the site-wise complementarity observed in Section~\ref{sec:exp_selection}, attention-head probes benefit most from ensembling, with AUROC gains of 0.046--0.062 across models, compared with 0.010--0.012 for layer-output probes (Appendix~\ref{app:cross_dataset_transfer}, Table~\ref{tab:table_cross_sites}).
These findings suggest that combining complementary attention heads improves the transferability of hallucination-related signals across datasets.

\section{Conclusion}
We introduced FLEET, an on-the-fly hallucination detection method that selectively ensembles linear probes trained on diverse internal representations.
Across three LLMs and three short-form factual QA benchmarks, FLEET achieved detection accuracy comparable to that of substantially larger nonlinear detectors.
FLEET also enabled early prediction of answer-level hallucinations using only a small fraction of each generated answer.
Ablations showed that selective ensembling consistently outperformed individual probes and generally outperformed ensembles of all probes.
By exploiting probe linearity, FLEET preserves offline predictions without storing high-dimensional activations.
Across batch sizes ranging from 1 to 64, FLEET added less than 1\% generation-time overhead on average, with negligible additional GPU memory usage.
These findings demonstrate that FLEET enables accurate and computationally efficient hallucination detection during generation.


\section*{Limitations}

\paragraph{Scope of the task.}
Our evaluation is limited to short-form, open-domain factual QA. Its effectiveness on long-form generation, where only some of the claims may be incorrect, and on detecting unfaithfulness to a given context has not been examined. FLEET predicts a single label for an entire answer and does not identify which part of it is hallucinated.

\paragraph{Models.}
Our evaluation is limited to dense, instruction-tuned LLMs ranging from 7B to 32B parameters.
Generalization to mixture-of-experts architectures and reasoning-specialized models remains unexplored.
FLEET also requires access to internal states, limiting its applicability to black-box models.

\paragraph{Labels.}
The labels follow the procedures published with each dataset, except that TriviaQA answers are labeled by alias containment instead of exact match (Appendix~\ref{app:datasets_details}), and they may contain errors.

\paragraph{Potential risks.}
FLEET may fail to detect some hallucinations or incorrectly flag factual answers. Therefore, its predictions should not be treated as guarantees of factual correctness, especially in high-stakes applications.

\section*{Acknowledgments}
This work was supported by JST K Program Japan Grant Number JPMJKP24C3.


\bibliography{custom}

\newpage
\clearpage

\appendix

\section{Probe Selection Details}
\label{app:selection}

\paragraph{Procedure.}
Individual probes are trained on the training split for every representation type, layer, and pooling (1,736 probes for Qwen2.5-7B and 2,240 for Llama-3.1-8B and Mistral-7B). Candidate subsets are built on the validation split with four strategies: \emph{top-$k$}, the $k$ probes with the highest validation AUROC; \emph{decorrelated top-$k$}, the same after skipping probes whose scores correlate at $|r| \ge 0.95$ with an already selected one; \emph{greedy}, forward selection that repeatedly adds the probe most increasing the AUROC of the averaged scores; and \emph{best per type}, the best probe of each representation type. We use $k \in \{1, 2, 4, 8, 16, 32, 48, 64, 96\}$ for the first three strategies; together with the best probe per type and the set of all probes, this gives 29 subsets, each paired with nine combiners, including averaging, majority voting, logistic regression, and gradient boosting, giving 261 candidate configurations. Each candidate is evaluated by 5-fold cross-validation repeated five times on the validation split; within each fold, the subset is re-selected on the training part only, so that the held-out part never influences which probes are chosen. Among the candidates whose cross-validated AUROC is within one standard deviation (at least 0.003) of the best and that contain at most 64 probes, the one with the fewest probes is adopted. The adopted strategy is then re-applied to the whole validation split, and the selected probes are combined by stacking, a class-balanced logistic regression on the standardized probe scores, whose regularization strength is chosen by 5-fold cross-validation from $\{0.003, 0.03, 0.3, 3\}$. All settings are identical across models and datasets, and the test split is never used.

\begin{table}[t]
\centering
\small
\begin{tabular}{llcr}
\toprule
Dataset & Model & Strategy & $|S|$ \\
\midrule
PreciseWikiQA & Llama-3.1-8B & top-$k$ & 32 \\
              & Qwen2.5-7B   & decorrelated top-$k$ & 8 \\
              & Mistral-7B   & decorrelated top-$k$ & 16 \\
\midrule
PopQA         & Llama-3.1-8B & top-$k$ & 48 \\
              & Qwen2.5-7B   & decorrelated top-$k$ & 32 \\
              & Mistral-7B   & decorrelated top-$k$ & 32 \\
\midrule
TriviaQA      & Llama-3.1-8B & decorrelated top-$k$ & 16 \\
              & Qwen2.5-7B   & top-$k$ & 4 \\
              & Mistral-7B   & decorrelated top-$k$ & 32 \\
\bottomrule
\end{tabular}
\caption{Configuration adopted by FLEET's selection in the main run (training seed 0): the subset strategy and the number of selected probes $|S|$. The stacking regularization is $C = 0.003$ in every setting.}
\label{tab:selected_configs}
\end{table}

\paragraph{Adopted configurations.}
Table~\ref{tab:selected_configs} lists the configuration adopted in the run reported in the main comparison (training seed 0). Decorrelated top-$k$ is adopted most often, indicating that the procedure favors complementary rather than merely individually strong probes. Over the five training seeds of Table~\ref{tab:table_main_fivetimes}, decorrelated top-$k$ is adopted in 32 of the 45 runs (71\%), top-$k$ in 8, best per type in 3, and greedy selection in 2, with 2 to 48 probes. In all nine settings, the stacking regularization $C = 0.003$ is selected, so that the stacking weights stay close to a weighted average of the standardized probe scores; this is consistent with the near-identical accuracy of stacking and averaging (Figure~\ref{fig:fig_ensemble_main}).

\section{Models, Datasets, Baselines}

\subsection{Models}
\label{app:model_details}
\input{table/app_models}

We use three widely used instruction-tuned LLMs in our experiments: Llama-3.1-8B-Instruct, Mistral-7B-Instruct-v0.3, and Qwen2.5-7B-Instruct. Table~\ref{tab:models} summarizes their architectural specifications relevant to FLEET, including the number of layers, hidden-state dimensionality, number of attention heads, and ffn dimensionality. All three models are dense decoder-only Transformers with grouped-query attention. For each model, FLEET trains probes at four types of internal representation sites: the layer output, attention-block output, ffn output, and each individual attention-head output. Since probes are trained separately for mean pooling and last-token pooling, the total number of probes is
\[
N = 2L(3+H),
\]
where $L$ is the number of layers and $H$ is the number of attention heads. This results in 2,240 probes for Llama-3.1-8B-Instruct and Mistral-7B-Instruct-v0.3, and 1,736 probes for Qwen2.5-7B-Instruct. To examine a larger scale, we additionally evaluate Qwen2.5-32B-Instruct on
PreciseWikiQA (Appendix~\ref{app:scale}), which yields 5,504 probes.

\subsection{Datasets}
\label{app:datasets_details}
\input{table/app_data_stats}
All three datasets consist of short factual questions. Each question is given to the LLM as a single user turn with its chat template and no system prompt, and the answer is generated by greedy decoding with at most 256 new tokens. Answers in which the model declines to answer are excluded from evaluation, as they are not hallucinations; every remaining answer is labeled as either correct or a hallucination. For all three datasets, we use 4,000 training, 1,000 validation, and 5,000 test questions (Table~\ref{tab:data_stats}).

\paragraph{PreciseWikiQA.}
PreciseWikiQA is the short-form, knowledge-intensive QA task of HalluLens~\cite{bang-etal-2025-hallulens}, whose questions are generated from Wikipedia pages. Since the HalluLens authors do not release a fixed set of questions, we use the version prepared and released by SteeringSafety~\cite{siu2026steeringsafety}\footnote{\url{https://github.com/wang-research-lab/SteeringSafety}}, with its train, validation, and test splits. Following HalluLens, answers are labeled by an LLM judge, Llama-3.1-70B-Instruct, in two steps. The judge first decides whether the answer abstains, that is, whether it states that it lacks the information, cannot verify it, or needs more context; abstaining answers are excluded. For the remaining answers, the judge compares the answer with the gold answer and classifies it as correct, incorrect, or unverifiable. Only correct answers are labeled as correct, and the others are labeled as hallucinations.

\paragraph{PopQA.}
PopQA~\cite{mallen-etal-2023-trust} contains questions about entities of varying popularity, generated from Wikidata triples. Because it is released as a single split, we divide it into training, validation, and test splits, grouping questions by their text so that identical questions never appear in more than one split. Questions whose text appears more than once with different answer sets are removed. Following the original evaluation, an answer is labeled correct if it contains any of the gold answers.

\paragraph{TriviaQA.}
We use the questions of TriviaQA~\cite{joshi-etal-2017-triviaqa} without evidence documents (the \texttt{rc.nocontext} configuration), pooling its training and validation splits. Questions that appear more than once (the same question paired with Wikipedia and with web evidence) are merged, and the pool is divided into training, validation, and test splits by question. The original evaluation uses normalized exact match against the gold answer and its aliases, but this fails for the free-form, sentence-level answers of instruction-tuned models, which rarely consist of the answer alone. We therefore label an answer correct if it contains the gold answer or any of its aliases, using the same rule as for PopQA.

\paragraph{Refusals in PopQA and TriviaQA.}
For PopQA and TriviaQA, refusals are identified by rules instead of an LLM judge. An answer is treated as a refusal if it does not contain the gold answer and begins with a refusal, a request for clarification, or a correction of the question's premise (e.g., ``I don't have information on \ldots'', ``Could you provide more context?''), without going on to commit to an answer. Restricting the rule to answers that do not contain the gold answer prevents a hedged but correct answer from being discarded.

\paragraph{Licenses.}
We use PreciseWikiQA from HalluLens, PopQA, and TriviaQA in accordance with their respective licensing terms. We do not redistribute the original datasets.

\subsection{Baselines}
\label{app:baselines}

We compare our method with three well-known hallucination detection approaches based on internal representations: SAPLMA, MIND, and MHAD. We also compare with uncertainty-based detectors that rely only on the model's output distribution.

\paragraph{SAPLMA~\cite{azaria-mitchell-2023-internal}.}
SAPLMA uses the hidden state of the last token from a specific transformer layer as input features. A 3-layer MLP is used as the classifier.

\paragraph{MIND~\cite{su-etal-2024-unsupervised}.}
MIND employs hidden states obtained by concatenating the mean-pooled representation of the final layer and the representation of the last token. A 4-layer MLP is used as the classifier.

\paragraph{MHAD~\cite{ijcai2025p929}.}
MHAD utilizes outputs from multiple internal components of the model, including attention block outputs (attn), hidden states (hs), and feed-forward networks (ffn).

\paragraph{Uncertainty-based detectors.}
These detectors are computed on exactly the same generated answers as all other methods, using one teacher-forced forward pass over the question and the answer. For every answer token, we obtain the log-probability of the generated token, the entropy of the predictive distribution, and the top-1 probability, and aggregate them over the answer: the mean and the minimum log-probability, the mean and the maximum entropy, and the mean top-1 probability. Every score is oriented so that a higher value indicates a hallucination; log-probabilities and top-1 probabilities are negated. We report each score in this fixed direction and never flip it on the test set. Perplexity is omitted, since it is a monotone function of the mean log-probability and yields the same AUROC. For P(True), the question and the generated answer are presented to the same model in the following prompt:
\begin{quote}\ttfamily
Question: \{question\}\\
Proposed Answer: \{answer\}\\
Is the proposed answer factually correct?\\
(A) True\\
(B) False\\
The proposed answer is:
\end{quote}
P(True) is computed from the next-token probabilities of the two option letters, and $1 - \text{P(True)}$ is used as the hallucination score. Answer length is also reported as a reference, not as a detector.

\section{Larger Model}
\label{app:scale}

To examine whether the findings hold at a larger scale, we apply all methods to Qwen2.5-32B-Instruct\footnote{\url{https://huggingface.co/Qwen/Qwen2.5-32B-Instruct}} on PreciseWikiQA, with the same protocol as for the other models; the model is split over two GPUs for generation and extraction, and labels are obtained with the same judge. FLEET remains on par with MHAD (0.830 $\pm$ 0.004 vs.\ 0.833 $\pm$ 0.001) and outperforms SAPLMA and MIND by 0.020 and 0.032 AUROC, while uncertainty-based detectors stay far behind (Table~\ref{tab:scale}). The benefit of ensembling grows with the model: the best validation-selected single probe reaches 0.803 on average over five seeds for both models, and combining the selected probes adds 0.027 AUROC for the 32B model, compared with 0.019 for the 7B model.

\begin{table}[t]
\centering
\small
\providecommand{\sd}[1]{{\scriptsize$\pm$#1}}
\begin{tabular}{lcc}
\toprule
Method & Qwen2.5-7B & Qwen2.5-32B \\
\midrule
\multicolumn{3}{l}{\textit{Uncertainty-based}} \\
\quad max entropy   & 0.660 & 0.685 \\
\quad mean entropy  & 0.626 & 0.666 \\
\quad P(True)       & 0.714 & 0.740 \\
\quad mean max-prob & 0.607 & 0.652 \\
\quad mean log-prob & 0.623 & 0.653 \\
\quad min log-prob  & 0.631 & 0.619 \\
\quad answer length & 0.508 & 0.545 \\
\midrule
\multicolumn{3}{l}{\textit{Internal-state detectors}} \\
\quad MHAD   & 0.810\sd{.002} & \textbf{0.833}\sd{.001} \\
\quad SAPLMA & 0.777\sd{.005} & 0.810\sd{.005} \\
\quad MIND   & 0.774\sd{.007} & 0.798\sd{.003} \\
\midrule
\multicolumn{3}{l}{\textit{Ours}} \\
\quad FLEET  & \textbf{0.822}\sd{.004} & 0.830\sd{.004} \\
\bottomrule
\end{tabular}
\caption{AUROC on PreciseWikiQA with Qwen2.5 models of two sizes, excluding refusals: mean and standard deviation over five training seeds on the published split. Uncertainty-based detectors involve no training. Best mean per column in bold.}
\label{tab:scale}
\end{table}

\section{Ablation}
\label{app:ablation}

\subsection{Effectiveness of Ensemble Learning}
\label{app:ensemble_effectiveness}
\begin{figure*}[t]
  \centering
  \includegraphics[width=\linewidth]{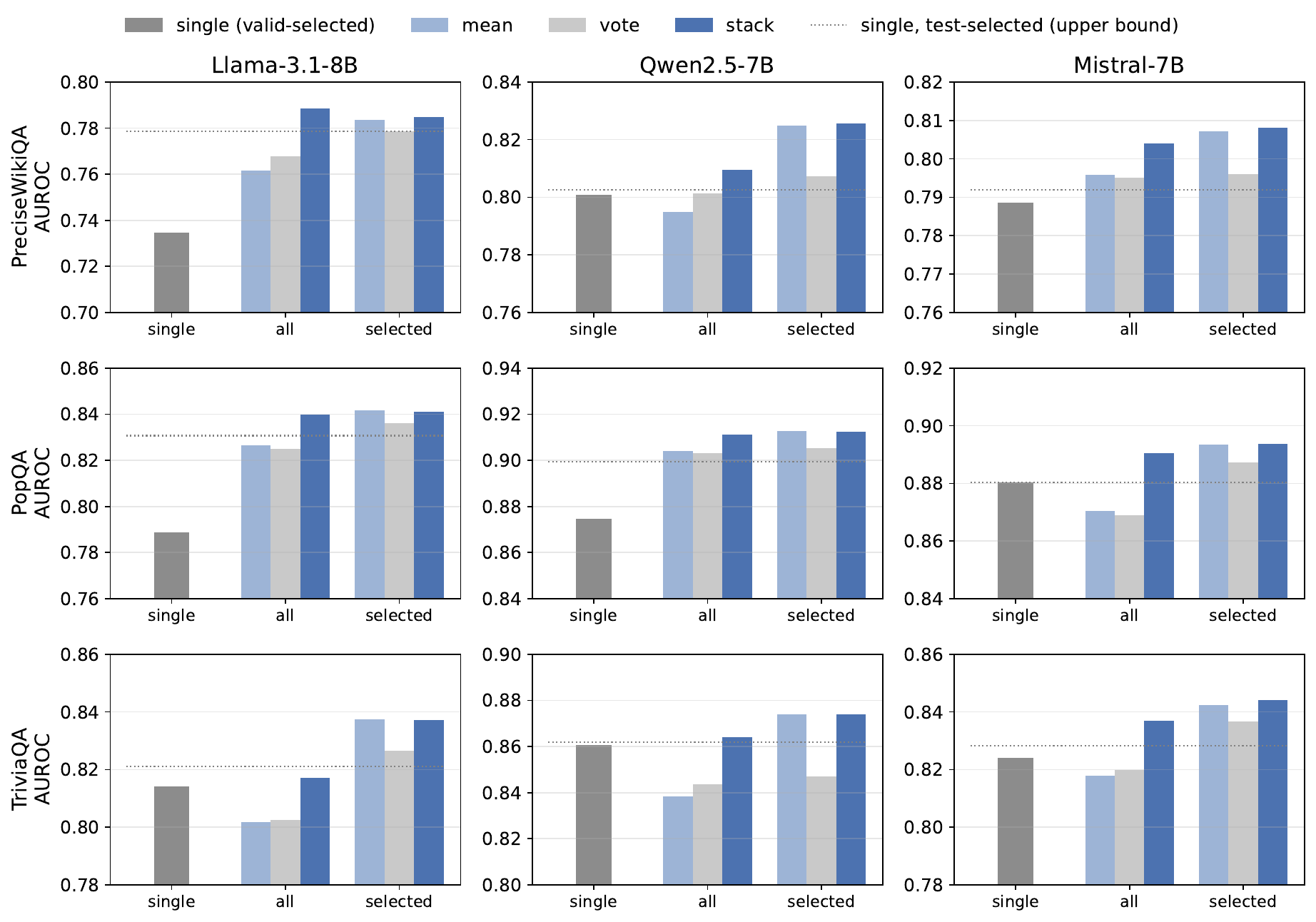}
  \caption{Effect of ensembling for every dataset (rows) and model (columns). Each panel compares the best single probe chosen on the validation set (single), ensembles of all probes without selection (all), and ensembles of the probes selected by FLEET (selected), each combined by averaging, majority voting, or stacking. The dotted line is the best single probe chosen on the test set, an upper bound that cannot be attained in practice. The range of the vertical axis differs across panels.}
  \label{fig:fig_ensemble_appendix}
\end{figure*}

\begin{figure*}[t]
  \centering
  \includegraphics[width=\linewidth]{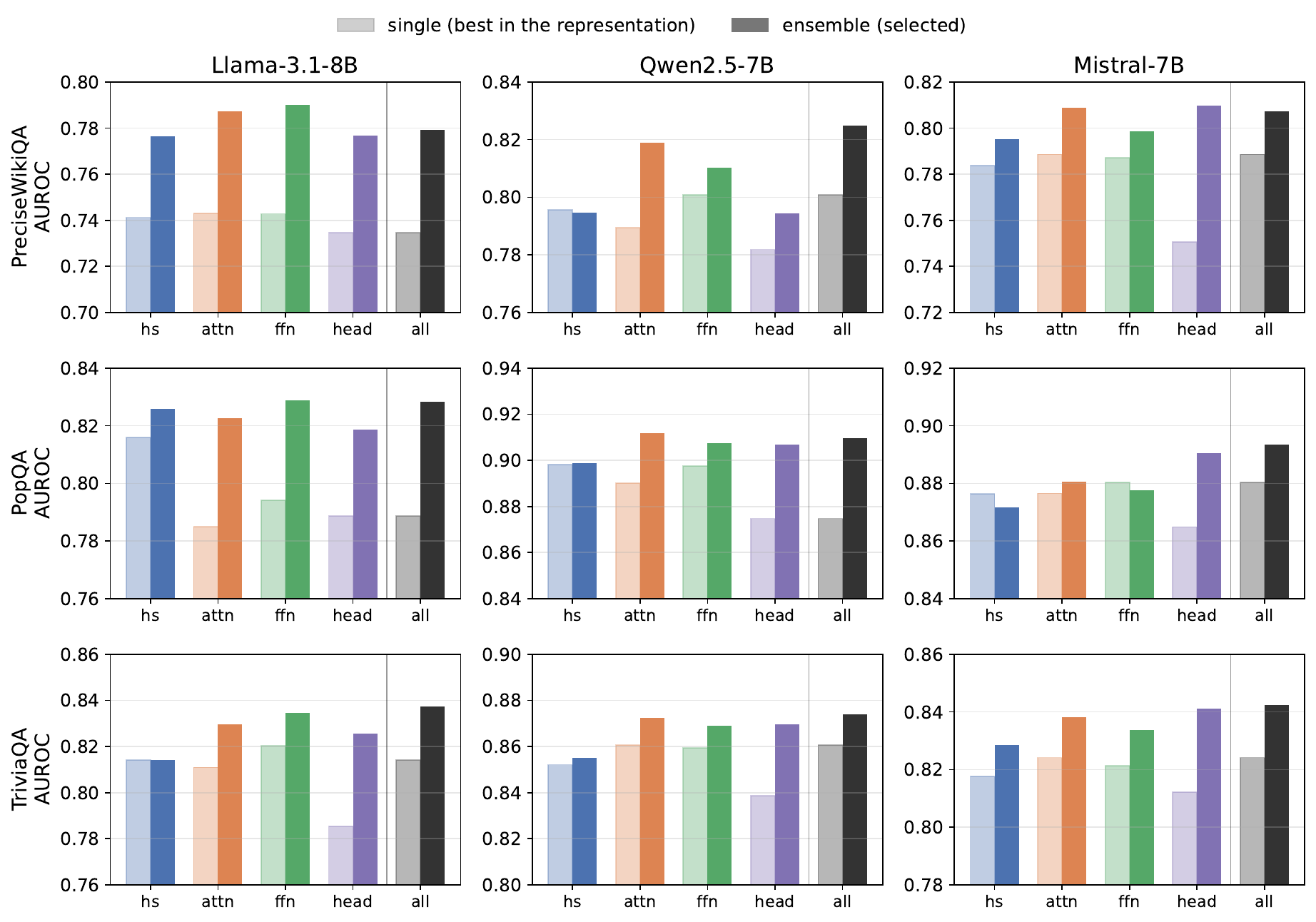}
  \caption{Single probe versus ensemble within each type of internal representation, for every dataset (rows) and model (columns). For each type (hs: layer output, attn: attention block, feed forward network: ffn, head: attention heads), the lighter bar is the best single probe of that type chosen on the validation set, and the darker bar is the ensemble obtained by running FLEET's selection on the probes of that type only. The rightmost pair uses probes of all types. The range of the vertical axis differs across panels.}
  \label{fig:fig_sites_appendix}
\end{figure*}

\paragraph{Ensembling and selection.}
Figure~\ref{fig:fig_ensemble_appendix} extends Figure~\ref{fig:fig_ensemble_main} to all nine settings. The ensemble of selected probes combined by stacking outperforms the best single probe in all nine settings, by 0.013 to 0.052 AUROC, and exceeds even the best single probe chosen on the test set in all nine settings. Selection is essential when probes are averaged: averaging the selected probes outperforms averaging all probes in all settings, because the many weak probes dilute the informative ones. With stacking, which can down-weight weak probes, the gain from selection is smaller and the selected ensemble is better in 8 of the nine settings, while using far fewer probes. Among the combiners applied to the selected probes, stacking and averaging differ by at most 0.002 AUROC, whereas majority voting is worse than averaging in all nine settings.

\paragraph{Ensembling within each representation.}
Figure~\ref{fig:fig_sites_appendix} shows that the benefit of ensembling holds within every type of internal representation. The ensemble outperforms the best single probe of the same type in 9 of the nine settings for the attention heads (by 0.034 on average) and the attention block (0.022), in 8 for the ffn (0.016), and in 6 for the layer output (0.007). The gain is largest for the attention heads, whose individual probes capture different signals, and smallest for the layer output, whose representations at successive layers are similar because the residual stream accumulates the contributions of the preceding layers. Combining probes across representation types can further improve detection accuracy, although it does not always outperform the best site-specific ensemble.

\subsection{Selection versus Random Subsets and Concatenation}
\label{app:selection_ablation}

To isolate the contribution of probe selection, we compare FLEET with random ensembles of the same size: $|S|$ probes drawn uniformly from all probes and combined by the same stacking, repeated 20 times. To separate the choice of representations from the choice of classifier, we also feed the inputs of FLEET's selected probes, concatenated, to a single logistic regression (Concat+linear) and to an MLP with one hidden layer of 256 units (Concat+MLP). Each part of the concatenated input is the input its probe sees (the top 128 principal components for full-width representations, the head output for attention heads), standardized on the training split. Both models are trained on the training split, with hyperparameters chosen on the validation split.

Table~\ref{tab:selection_ablation} shows that FLEET outperforms the random ensembles in all nine settings, by 0.006 to 0.043 AUROC (0.024 on average), and the gap exceeds the standard deviation over the random draws in every setting. Given the selected representations, Concat+linear performs on par with FLEET (within 0.008 AUROC, slightly higher in six settings), whereas Concat+MLP is less accurate in all nine settings, likely because it overfits the high-dimensional input. The accuracy thus stems from the selection of representations rather than from the classifier, and a linear combination, which allows exact streaming computation, suffices.

\begin{table*}[t]
\centering
\small
\begin{tabular}{llccccc}
\toprule
Dataset & Model & FLEET & Concat+linear & Concat+MLP & Random (mean $\pm$ sd) & $|S|$ \\
\midrule
PreciseWikiQA & Llama-3.1-8B & 0.785 & \textbf{0.793} & 0.770 & 0.760 $\pm$ 0.013 & 32 \\
              & Qwen2.5-7B   & \textbf{0.826} & 0.823 & 0.793 & 0.783 $\pm$ 0.016 & 8 \\
              & Mistral-7B   & \textbf{0.808} & 0.805 & 0.784 & 0.791 $\pm$ 0.007 & 16 \\
\midrule
PopQA         & Llama-3.1-8B & 0.841 & \textbf{0.845} & 0.832 & 0.829 $\pm$ 0.003 & 48 \\
              & Qwen2.5-7B   & 0.912 & \textbf{0.916} & 0.906 & 0.906 $\pm$ 0.002 & 32 \\
              & Mistral-7B   & 0.894 & \textbf{0.897} & 0.887 & 0.879 $\pm$ 0.004 & 32 \\
\midrule
TriviaQA      & Llama-3.1-8B & \textbf{0.837} & 0.835 & 0.820 & 0.804 $\pm$ 0.013 & 16 \\
              & Qwen2.5-7B   & 0.874 & \textbf{0.875} & 0.847 & 0.832 $\pm$ 0.015 & 4 \\
              & Mistral-7B   & 0.844 & \textbf{0.846} & 0.830 & 0.823 $\pm$ 0.005 & 32 \\
\bottomrule
\end{tabular}
\caption{FLEET versus alternatives built on the same selected representations and versus random ensembles of the same size ($|S|$ probes drawn from all probes and combined by the same stacking; mean $\pm$ sd over 20 draws), in the main run (training seed 0). The best of the first three columns per row is in bold; FLEET and Concat+linear differ by at most 0.008.}
\label{tab:selection_ablation}
\end{table*}

\input{table/table_pca_appendix}
\input{table/table_pca_main}

\subsection{Effect of PCA-based Dimensionality Reduction}
\label{app:pca}

Table~\ref{tab:table_pca_appendix} presents the effect of PCA-based dimensionality reduction across all nine model--dataset settings.
PCA improves the AUROC of individual probes by 0.015 on average, with a maximum gain of 0.038 for Mistral-7B on PreciseWikiQA.
For stacking ensembles, PCA yields a modest average improvement of 0.004 AUROC (Table~\ref{tab:pca_main}), although it slightly reduces performance in some settings.
These results suggest that PCA is particularly beneficial for individual probes, while its effect on ensemble accuracy is relatively modest.

\subsection{Cross Dataset Transfer}
\label{app:cross_dataset_transfer}
\input{table/table_cross_appendix}
\input{table/table_cross_sites}

We apply each detector, trained on one dataset, to the other two datasets without retraining, using the stored internal representations of the same model.

\paragraph{ID and CD accuracy.}
Table~\ref{tab:table_cross_appendix} reports, for every model and test set, the AUROC of the detector trained on that dataset (In-Dataset; ID) and the mean AUROC of the detectors trained on the other two datasets (Cross-Dataset; CD). FLEET achieves the highest or joint-highest CD AUROC in six of the nine settings, and the highest CD AUROC averaged over the three test sets for every model (0.759, 0.811, and 0.793 for Llama, Qwen, and Mistral, compared with 0.749, 0.806, and 0.787 for MHAD). Its drop from ID to CD ($-0.020$ to $-0.083$) is comparable to that of the existing methods, so the advantage in CD AUROC mainly carries over from its higher ID AUROC rather than from a smaller drop. The single probe chosen on the validation set is the least robust: its drop reaches $-0.161$ (Llama on TriviaQA) and $-0.109$ (Qwen on TriviaQA), as the layer and representation chosen on one dataset can be far from optimal on another.

\paragraph{Ensembling within each representation under transfer.}
Table~\ref{tab:table_cross_sites} shows that the ensemble outperforms the best single probe of the same type for every type of internal representation. The gain is largest for the attention heads ($+0.046$ to $+0.062$), whose single probe transfers worst (0.676 to 0.750): a single head fits the training dataset closely, and combining many heads cancels out this specialization.

\section{Computational Cost: Setup and Additional Model}
\label{app:efficiency}

\paragraph{Hardware, configuration, and protocol.}
All runtime measurements use a single NVIDIA RTX 6000 Ada Generation GPU (48\,GB) with PyTorch 2.5.1 (CUDA 12.4) and transformers 4.51.3, in bfloat16. Every method runs on the same greedy decoding loop with a key--value cache. We decode prompts from the PreciseWikiQA test split (128 for Qwen2.5-7B and 256 for Llama-3.1-8B), forcing exactly 256 new tokens per answer so that every method processes the same number of tokens, at batch sizes from 1 to 64. Each configuration is timed three times and the mean is reported; peak memory is the maximum GPU memory recorded by PyTorch during the run. Overheads are relative to the same loop without detection on the same model and batch size; this loop is 1.6--3.2\% slower than Hugging Face \texttt{generate()}. The existing detectors use their trained classifiers and original prediction code; the representations they require are collected by forward hooks during decoding and pooled after generation, so no method performs a second forward pass.

\paragraph{Llama-3.1-8B.}
Table~\ref{tab:cost_llama} extends the measurements of Figures~\ref{fig:fig_tradeoff} and~\ref{fig:fig_memory_size} (Section~\ref{sec:exp_streaming}) to Llama-3.1-8B. The results agree with those for Qwen2.5-7B: FLEET adds at most 1.3\% to generation time at every batch size, and less than 1\% from batch size 2 onward, and requires negligible additional memory. Methods that retain representations grow in memory with the batch size, up to 4.0\,GiB for MIND at batch size 64. The same FLEET detector applied to retained vectors needs 2.75\,GiB more at batch size 64, which streaming removes without changing the predictions. Pooling the vectors during decoding also avoids this memory but costs more time than streaming scalars at small batch sizes (2.6--2.9\% up to batch size 8). Differences within about $\pm 0.5\%$ are within the variation across repetitions.

\begin{table*}[t]
\centering
\small
\begin{tabular}{lrrrrrrr}
\toprule
Batch size & 1 & 2 & 4 & 8 & 16 & 32 & 64 \\
\midrule
\multicolumn{8}{l}{\textit{Generation only}} \\
\quad throughput (tokens/s) & 38.7 & 72.1 & 143.3 & 285.4 & 552.3 & 892.1 & 1267.9 \\
\quad peak memory (GiB) & 15.12 & 15.18 & 15.26 & 15.45 & 15.82 & 16.56 & 18.05 \\
\midrule
\multicolumn{8}{l}{\textit{Time overhead (\%)}} \\
\quad FLEET (streaming)    & +1.3 & +0.7 & $-$0.1 & +0.7 & 0.0 & +0.4 & +0.4 \\
\quad FLEET (vectors pooled during decoding) & +2.9 & +2.7 & +2.8 & +2.6 & +1.7 & +0.3 & +0.2 \\
\quad FLEET (vectors kept) & +2.0 & +2.2 & +1.9 & +1.3 & +1.6 & +0.2 & +0.2 \\
\quad MHAD   & +2.2 & +1.9 & +1.2 & +1.6 & +0.8 & +0.2 & +0.4 \\
\quad SAPLMA & +0.1 & +0.3 & +0.3 & +0.7 & $-$0.4 & 0.0 & 0.0 \\
\quad MIND   & +5.9 & +6.3 & +5.6 & +6.0 & +4.3 & +1.8 & +1.3 \\
\midrule
\multicolumn{8}{l}{\textit{Additional peak memory (GiB)}} \\
\quad FLEET (streaming)    & 0.00 & 0.00 & 0.00 & 0.00 & 0.01 & 0.01 & 0.01 \\
\quad FLEET (vectors pooled during decoding) & 0.00 & 0.00 & 0.00 & 0.00 & 0.01 & 0.01 & 0.02 \\
\quad FLEET (vectors kept) & 0.04 & 0.08 & 0.17 & 0.34 & 0.69 & 1.38 & 2.75 \\
\quad MHAD   & 0.01 & 0.02 & 0.06 & 0.12 & 0.25 & 0.50 & 1.00 \\
\quad SAPLMA & 0.00 & 0.00 & 0.01 & 0.01 & 0.03 & 0.06 & 0.12 \\
\quad MIND   & 0.06 & 0.11 & 0.25 & 0.50 & 1.00 & 2.00 & 4.00 \\
\bottomrule
\end{tabular}
\caption{Runtime cost on Llama-3.1-8B: throughput and peak memory of the decoding loop without detection, and the time overhead and additional peak memory of each method relative to it, over batch sizes.}
\label{tab:cost_llama}
\end{table*}

\begin{table*}[t]
\centering
\small
\begin{tabular}{llrrr}
\toprule
Dataset & Model & Probes & Selection & Total \\
& & (min) & (min) & (min) \\
\midrule
PreciseWikiQA & Llama-3.1-8B & 0.9 & 4.3 & 5.3\,$\pm$\,0.4 \\
              & Qwen2.5-7B   & 2.8 & 8.6 & 11.4\,$\pm$\,0.5 \\
              & Mistral-7B   & 3.3 & 14.0 & 17.3\,$\pm$\,0.8 \\
\midrule
PopQA         & Llama-3.1-8B & 2.2 & 7.7 & 9.9\,$\pm$\,0.3 \\
              & Qwen2.5-7B   & 3.0 & 7.4 & 10.3\,$\pm$\,0.4 \\
              & Mistral-7B   & 3.7 & 11.2 & 14.9\,$\pm$\,0.4 \\
\midrule
TriviaQA      & Llama-3.1-8B & 3.6 & 14.7 & 18.4\,$\pm$\,2.8 \\
              & Qwen2.5-7B   & 3.2 & 9.1 & 12.3\,$\pm$\,0.4 \\
              & Mistral-7B   & 4.0 & 13.2 & 17.2\,$\pm$\,0.4 \\
\bottomrule
\end{tabular}
\caption{One-time setup cost of FLEET on a single NVIDIA RTX 6000 Ada GPU: training all probes and running the selection (261 candidate configurations evaluated by 5$\times$5-fold cross-validation on the validation split), mean over five training seeds ($\pm$ sd for the total).}
\label{tab:setup_cost}
\end{table*}

\paragraph{One-time setup cost.}
Table~\ref{tab:setup_cost} reports the one-time cost of setting up FLEET, separately from the inference cost: the wall-clock time of training all probes and of the selection procedure on a single GPU, averaged over the five training seeds. Setup takes 5 to 18 minutes per model and dataset, most of which is the selection. Several runs were executed concurrently and shared the storage, so these times are upper estimates for a dedicated run. Extracting the representations and obtaining labels, which any supervised detector requires, are not included.

\end{document}

%% file: figure/fig2.tex
%
%
\begingroup
\definecolor{chs}{HTML}{4C72B0}
\definecolor{cattn}{HTML}{DD8452}
\definecolor{cffn}{HTML}{55A868}
\definecolor{chead}{HTML}{8172B3}
\definecolor{cbg}{HTML}{F7F7F7}
\definecolor{cgray}{HTML}{808080}%
\tikzset{
  >={Stealth[length=1.8mm]},
  ptitle/.style={anchor=north west, font=\small\bfseries, inner sep=4pt},
  lbl/.style={font=\scriptsize, align=center, inner sep=1pt},
  note/.style={font=\scriptsize, align=left, text=black!75, inner sep=1pt},
  arr/.style={->, black!65, line width=0.6pt},
  box/.style={draw=black!50, rounded corners=2pt, fill=white, font=\scriptsize,
              align=center, inner sep=3pt},
  probe/.style={rectangle, minimum size=0.22cm, inner sep=0pt,
                draw=white, line width=0.3pt},
  sel/.style={draw=black, line width=0.9pt},
  tok/.style={draw=black!60, rounded corners=1pt, fill=white, font=\scriptsize,
              minimum width=0.62cm, minimum height=0.40cm, inner sep=1pt},
  hid/.style={draw=black!40, rounded corners=1pt, fill=black!6, font=\scriptsize,
              minimum width=0.72cm, minimum height=0.40cm, inner sep=1pt},
  sc/.style={circle, minimum size=0.15cm, inner sep=0pt, draw=white, line width=0.3pt},
}%
\begin{tikzpicture}

\fill[cbg, draw=cgray!60, rounded corners=3pt] (0,0.7) rectangle (7.7,6.0);
\node[ptitle] at (0,6.0) {(1) Ensembling Linear Probes};

\node[font=\scriptsize\bfseries] at (1.95,5.26) {LLM };
\draw[black!50, rounded corners=1pt, fill=white] (0.55,4.65) rectangle (3.35,5.05);
\node[font=\tiny, anchor=east] at (0.52,4.85) {$1$};
\fill[chs]   (0.7,4.73) rectangle (1.25,4.97);
\fill[cattn] (1.35,4.73) rectangle (1.9,4.97);
\fill[cffn]  (2,4.73) rectangle (2.55,4.97);
\fill[chead] (2.65,4.73) rectangle (2.75,4.97);
\fill[chead] (2.78,4.73) rectangle (2.88,4.97);
\fill[chead] (2.91,4.73) rectangle (3.01,4.97);
\fill[chead] (3.04,4.73) rectangle (3.14,4.97);
\fill[chead] (3.17,4.73) rectangle (3.27,4.97);
\draw[black!50, rounded corners=1pt, fill=white] (0.55,4.15) rectangle (3.35,4.55);
\node[font=\tiny, anchor=east] at (0.52,4.35) {$2$};
\fill[chs]   (0.7,4.23) rectangle (1.25,4.47);
\fill[cattn] (1.35,4.23) rectangle (1.9,4.47);
\fill[cffn]  (2,4.23) rectangle (2.55,4.47);
\fill[chead] (2.65,4.23) rectangle (2.75,4.47);
\fill[chead] (2.78,4.23) rectangle (2.88,4.47);
\fill[chead] (2.91,4.23) rectangle (3.01,4.47);
\fill[chead] (3.04,4.23) rectangle (3.14,4.47);
\fill[chead] (3.17,4.23) rectangle (3.27,4.47);
\draw[black!50, rounded corners=1pt, fill=white] (0.55,3.65) rectangle (3.35,4.05);
\node[font=\tiny, anchor=east] at (0.52,3.85) {$\ell$};
\fill[chs]   (0.7,3.73) rectangle (1.25,3.97);
\fill[cattn] (1.35,3.73) rectangle (1.9,3.97);
\fill[cffn]  (2,3.73) rectangle (2.55,3.97);
\fill[chead] (2.65,3.73) rectangle (2.75,3.97);
\fill[chead] (2.78,3.73) rectangle (2.88,3.97);
\fill[chead] (2.91,3.73) rectangle (3.01,3.97);
\fill[chead] (3.04,3.73) rectangle (3.14,3.97);
\fill[chead] (3.17,3.73) rectangle (3.27,3.97);
\draw[black!50, rounded corners=1pt, fill=white] (0.55,2.7) rectangle (3.35,3.1);
\node[font=\tiny, anchor=east] at (0.52,2.9) {$L$};
\fill[chs]   (0.7,2.78) rectangle (1.25,3.02);
\fill[cattn] (1.35,2.78) rectangle (1.9,3.02);
\fill[cffn]  (2,2.78) rectangle (2.55,3.02);
\fill[chead] (2.65,2.78) rectangle (2.75,3.02);
\fill[chead] (2.78,2.78) rectangle (2.88,3.02);
\fill[chead] (2.91,2.78) rectangle (3.01,3.02);
\fill[chead] (3.04,2.78) rectangle (3.14,3.02);
\fill[chead] (3.17,2.78) rectangle (3.27,3.02);
\node[font=\scriptsize] at (1.95,3.48) {$\vdots$};
\node[font=\tiny, rotate=90] at (0.18,3.95) {layer};
\node[lbl, anchor=north] at (0.98,2.6) {\textcolor{chs}{\textbf{hs}}};
\node[lbl, anchor=north, text=cattn, font=\scriptsize\bfseries] at (1.63,2.6) {attn\\block};
\node[lbl, anchor=north] at (2.28,2.6) {\textcolor{cffn}{\textbf{ffn}}};
\node[lbl, anchor=north, text=chead, font=\scriptsize\bfseries] at (2.98,2.6) {attn\\head};
\node[lbl] at (1.95,1.5) {pooled over the answer:\\\textbf{mean} or \textbf{last} token};

\draw[arr] (3.5,3.95) -- (4.15,3.95);

\node[probe, fill=chs!50] at (4.40,4.95) {};
\node[probe, fill=chs!50] at (4.67,4.95) {};
\node[probe, fill=cattn!50] at (4.94,4.95) {};
\node[probe, fill=cattn!50] at (5.21,4.95) {};
\node[probe, fill=cffn!50] at (5.48,4.95) {};
\node[probe, fill=cffn!50] at (5.75,4.95) {};
\node[probe, fill=chead!50] at (6.02,4.95) {};
\node[probe, fill=chead!50] at (6.29,4.95) {};
\node[probe, fill=chead!50] at (6.56,4.95) {};
\node[probe, fill=chead!50] at (6.83,4.95) {};
\node[probe, fill=chead!50] at (7.10,4.95) {};
\node[probe, fill=chs!50] at (4.40,4.68) {};
\node[probe, fill=chs!50] at (4.67,4.68) {};
\node[probe, fill=cattn!50] at (4.94,4.68) {};
\node[probe, fill=cattn!50] at (5.21,4.68) {};
\node[probe, fill=cffn!50] at (5.48,4.68) {};
\node[probe, fill=cffn!50] at (5.75,4.68) {};
\node[probe, fill=chead!50] at (6.02,4.68) {};
\node[probe, fill=chead!50] at (6.29,4.68) {};
\node[probe, fill=chead!50] at (6.56,4.68) {};
\node[probe, fill=chead!50] at (6.83,4.68) {};
\node[probe, fill=chead!50] at (7.10,4.68) {};
\node[probe, fill=chs!50] at (4.40,4.41) {};
\node[probe, fill=chs!50] at (4.67,4.41) {};
\node[probe, fill=cattn!50] at (4.94,4.41) {};
\node[probe, fill=cattn!50] at (5.21,4.41) {};
\node[probe, fill=cffn!50] at (5.48,4.41) {};
\node[probe, fill=cffn!50] at (5.75,4.41) {};
\node[probe, fill=chead!50] at (6.02,4.41) {};
\node[probe, fill=chead!50] at (6.29,4.41) {};
\node[probe, fill=chead!50] at (6.56,4.41) {};
\node[probe, fill=chead!50] at (6.83,4.41) {};
\node[probe, fill=chead!50] at (7.10,4.41) {};
\node[probe, fill=chs!50] at (4.40,4.14) {};
\node[probe, fill=chs!50] at (4.67,4.14) {};
\node[probe, fill=cattn!50] at (4.94,4.14) {};
\node[probe, fill=cattn!50] at (5.21,4.14) {};
\node[probe, fill=cffn!50] at (5.48,4.14) {};
\node[probe, fill=cffn!50] at (5.75,4.14) {};
\node[probe, fill=chead!50] at (6.02,4.14) {};
\node[probe, fill=chead!50] at (6.29,4.14) {};
\node[probe, fill=chead!50] at (6.56,4.14) {};
\node[probe, fill=chead!50] at (6.83,4.14) {};
\node[probe, fill=chead!50] at (7.10,4.14) {};
\node[probe, fill=chs!50] at (4.40,3.87) {};
\node[probe, fill=chs!50] at (4.67,3.87) {};
\node[probe, fill=cattn!50] at (4.94,3.87) {};
\node[probe, fill=cattn!50] at (5.21,3.87) {};
\node[probe, fill=cffn!50] at (5.48,3.87) {};
\node[probe, fill=cffn!50] at (5.75,3.87) {};
\node[probe, fill=chead!50] at (6.02,3.87) {};
\node[probe, fill=chead!50] at (6.29,3.87) {};
\node[probe, fill=chead!50] at (6.56,3.87) {};
\node[probe, fill=chead!50] at (6.83,3.87) {};
\node[probe, fill=chead!50] at (7.10,3.87) {};
\node[probe, fill=chs!50] at (4.40,3.60) {};
\node[probe, fill=chs!50] at (4.67,3.60) {};
\node[probe, fill=cattn!50] at (4.94,3.60) {};
\node[probe, fill=cattn!50] at (5.21,3.60) {};
\node[probe, fill=cffn!50] at (5.48,3.60) {};
\node[probe, fill=cffn!50] at (5.75,3.60) {};
\node[probe, fill=chead!50] at (6.02,3.60) {};
\node[probe, fill=chead!50] at (6.29,3.60) {};
\node[probe, fill=chead!50] at (6.56,3.60) {};
\node[probe, fill=chead!50] at (6.83,3.60) {};
\node[probe, fill=chead!50] at (7.10,3.60) {};
\node[probe, fill=chs!50] at (4.40,3.33) {};
\node[probe, fill=chs!50] at (4.67,3.33) {};
\node[probe, fill=cattn!50] at (4.94,3.33) {};
\node[probe, fill=cattn!50] at (5.21,3.33) {};
\node[probe, fill=cffn!50] at (5.48,3.33) {};
\node[probe, fill=cffn!50] at (5.75,3.33) {};
\node[probe, fill=chead!50] at (6.02,3.33) {};
\node[probe, fill=chead!50] at (6.29,3.33) {};
\node[probe, fill=chead!50] at (6.56,3.33) {};
\node[probe, fill=chead!50] at (6.83,3.33) {};
\node[probe, fill=chead!50] at (7.10,3.33) {};
\node[probe, fill=chs!50] at (4.40,3.06) {};
\node[probe, fill=chs!50] at (4.67,3.06) {};
\node[probe, fill=cattn!50] at (4.94,3.06) {};
\node[probe, fill=cattn!50] at (5.21,3.06) {};
\node[probe, fill=cffn!50] at (5.48,3.06) {};
\node[probe, fill=cffn!50] at (5.75,3.06) {};
\node[probe, fill=chead!50] at (6.02,3.06) {};
\node[probe, fill=chead!50] at (6.29,3.06) {};
\node[probe, fill=chead!50] at (6.56,3.06) {};
\node[probe, fill=chead!50] at (6.83,3.06) {};
\node[probe, fill=chead!50] at (7.10,3.06) {};
\node[probe, fill=cattn, sel] at (4.94,4.68) {};
\node[probe, fill=chead, sel] at (6.29,4.41) {};
\node[probe, fill=chs, sel] at (4.40,4.14) {};
\node[probe, fill=cffn, sel] at (5.75,4.14) {};
\node[probe, fill=chead, sel] at (6.83,3.87) {};
\node[probe, fill=cattn, sel] at (5.21,3.60) {};
\node[probe, fill=chead, sel] at (7.10,3.33) {};
\node[lbl, anchor=south] at (5.75,5.13) { \textbf{Linear Probes}};
\node[lbl, anchor=north, text=black!70] at (5.75,2.85)
     {logistic regression each\\
(PCA$\to$128, folded into $w$)};

\node[box, anchor=north, align=left] at (5.65,2.05)
     {1. rank by valid AUROC\\2. select subset $S$ by nested CV\\3. train stack $g$ };

\begin{scope}[xshift=223pt]
\fill[cbg, draw=cgray!60, rounded corners=3pt] (0.01,0.7) rectangle (8.31,6);
\node[draw=none, node font=\footnotesize] at (2.86,3.01) {$z_{j,3}$};
\node[ptitle] at (0,6.0) {(2) Streaming Detection during Inference};

\draw[->, black!50] (0.30,5.18) -- (5.35,5.18) node[right, font=\tiny, at end] {token generation};
\node[tok] (t1) at (0.75,4.65) {LLM};
\node[hid] (h1) at (0.75,3.85) {$h_1^j$};
\draw[->, black!40] (t1) -- (h1);
\draw[->, black!40] (0.75,3.60) -- (0.75,3.24);
\node[tok] (t2) at (1.80,4.65) {LLM};
\node[hid] (h2) at (1.80,3.85) {$h_2^j$};
\draw[->, black!40] (t2) -- (h2);
\draw[->, black!40] (1.80,3.60) -- (1.80,3.24);
\node[tok] (t3) at (2.85,4.65) {LLM};
\node[hid] (h3) at (2.85,3.85) {$h_3^j$};
\draw[->, black!40] (t3) -- (h3);
\draw[->, black!40] (2.85,3.60) -- (2.85,3.24);
\node[tok] (t4) at (4.85,4.65) {LLM};
\node[hid] (h4) at (4.85,3.85) {$h_T^j$};
\draw[->, black!40] (t4) -- (h4);
\draw[->, black!40] (4.85,3.60) -- (4.85,3.24);
\node[font=\small] at (3.85,4.65) {$\cdots$};
\node[font=\small] at (3.85,3.85) {$\cdots$};
\node[font=\small] at (3.85,3.04) {$\cdots$};

\node[note, anchor=west] at (5.58,4.65) {apply each probe \(j\)};
\node[note, anchor=west, align=center] at (0.52,2.2) {pooling  \\scalar scores};
\node[note, anchor=west, minimum width=67pt, align=center] at (5.4,3.85) {hook target $h^j_t$\\ discarded after scoring};
\node[note, anchor=west] at (5.58,3.05) {$z_{j,t} = w_j^{\!\top} h_{j,t} + b_j$\\one scalar per probe};
\node[draw=none, rounded corners=2pt, fill=none, font=\scriptsize, align=left,
      inner sep=3pt, anchor=west] at (5.45,2.5)
     {($w$ : PCA folded in)};
\draw[decorate, decoration={brace, mirror, amplitude=4pt}, black!60]
     (0.35,2.85) -- (5.25,2.85);

\node[box, align=left] (acc) at (3.63,2.2)
{$s_j = \tfrac{1}{T}\sum_t z_{j,t}$ (mean)\\
$\,\,\,\,\,\,\,= z_{j,T}\,\,\,\,\,\,\,\,\,\,\,\,\,\,\,$ (last)
};

\node[box] (sig) at (5.01,1.18) {$p = \sigma\bigl(g(\mathbf{s})\bigr)$};

\end{scope}

\node[lbl, anchor=west] at ($(sig.east)+(0.15,0.0)$)
{: P(hallucination)};

\node[box, align=center, draw=none, fill=none] at (10.00,1.15)
{
$\mathbf{s} = [s_1, s_2, \ldots, s_M]$\\
selected probe scores
};



\end{tikzpicture}
\endgroup

%% file: table/table_main_fivetimes.tex
\begin{table*}[t]
\centering
\small
\setlength{\tabcolsep}{4pt}
\providecommand{\sd}[1]{{\scriptsize$\pm$#1}}
\begin{adjustbox}{max width=\textwidth}
\begin{tabular}{lccccccccc}
\toprule
& \multicolumn{3}{c}{PreciseWikiQA} & \multicolumn{3}{c}{PopQA} & \multicolumn{3}{c}{TriviaQA} \\
\cmidrule(lr){2-4} \cmidrule(lr){5-7} \cmidrule(lr){8-10}
Method & Llama & Qwen & Mistral & Llama & Qwen & Mistral & Llama & Qwen & Mistral \\
\cmidrule(r){1-1} \cmidrule(lr){2-2} \cmidrule(lr){3-3} \cmidrule(lr){4-4} \cmidrule(lr){5-5} \cmidrule(lr){6-6} \cmidrule(lr){7-7} \cmidrule(lr){8-8} \cmidrule(lr){9-9} \cmidrule(l){10-10}
\rowcolor[HTML]{EFEFEF}\multicolumn{10}{l}{\textit{Uncertainty-based}} \\
\quad max entropy & 0.768 & 0.660 & 0.617 & 0.761 & 0.732 & 0.688 & 0.758 & 0.729 & 0.618 \\
\quad mean entropy & 0.749 & 0.626 & 0.615 & 0.768 & 0.756 & 0.703 & 0.746 & 0.701 & 0.625 \\
\quad P(True) & 0.678 & 0.714 & 0.625 & 0.668 & 0.651 & 0.679 & 0.720 & 0.735 & 0.682 \\
\quad mean max-prob & 0.725 & 0.607 & 0.606 & 0.752 & 0.738 & 0.690 & 0.712 & 0.675 & 0.611 \\
\quad mean log-prob & 0.736 & 0.623 & 0.520 & 0.755 & 0.740 & 0.502 & 0.719 & 0.686 & 0.500 \\
\quad min log-prob & 0.751 & 0.631 & 0.504 & 0.734 & 0.709 & 0.441 & 0.720 & 0.676 & 0.434 \\
\quad answer length & 0.649 & 0.508 & 0.533 & 0.687 & 0.590 & 0.573 & 0.591 & 0.560 & 0.550 \\ \cmidrule(r){1-1} \cmidrule(lr){2-2} \cmidrule(lr){3-3} \cmidrule(lr){4-4} \cmidrule(lr){5-5} \cmidrule(lr){6-6} \cmidrule(lr){7-7} \cmidrule(lr){8-8} \cmidrule(lr){9-9} \cmidrule(l){10-10}
\rowcolor[HTML]{EFEFEF}\multicolumn{10}{l}{\textit{Internal-state detectors}}\\
\quad MHAD & 0.778\sd{.002} & 0.810\sd{.002} & 0.807\sd{.004} & \textbf{0.841}\sd{.001} & 0.907\sd{.001} & 0.890\sd{.001} & \textbf{0.837}\sd{.001} & 0.862\sd{.001} & 0.841\sd{.001} \\
\quad SAPLMA & 0.773\sd{.012} & 0.777\sd{.005} & 0.767\sd{.004} & 0.814\sd{.002} & 0.881\sd{.002} & 0.847\sd{.002} & 0.824\sd{.007} & 0.848\sd{.001} & 0.820\sd{.003} \\
\quad MIND & 0.748\sd{.006} & 0.774\sd{.007} & 0.785\sd{.002} & 0.826\sd{.002} & 0.893\sd{.004} & 0.877\sd{.001} & 0.796\sd{.002} & 0.830\sd{.002} & 0.809\sd{.002} \\
\cmidrule(r){1-1} \cmidrule(lr){2-2} \cmidrule(lr){3-3} \cmidrule(lr){4-4} \cmidrule(lr){5-5} \cmidrule(lr){6-6} \cmidrule(lr){7-7} \cmidrule(lr){8-8} \cmidrule(lr){9-9} \cmidrule(l){10-10}
\rowcolor[HTML]{EFEFEF}\multicolumn{10}{l}{\textit{Ours}} \\
\quad FLEET & \textbf{0.789}\sd{.002} & \textbf{0.822}\sd{.004} & \textbf{0.810}\sd{.001} & 0.832\sd{.012} & \textbf{0.912}\sd{.002} & \textbf{0.894}\sd{.000} & 0.834\sd{.003} & \textbf{0.870}\sd{.003} & \textbf{0.844}\sd{.001} \\
\bottomrule
\end{tabular}
\end{adjustbox}
\caption{AUROC on the test sets of three datasets with three LLMs, excluding refusals: mean and standard deviation over five training seeds with fixed data splits. Uncertainty-based detectors involve no training or randomness and give the same value for every seed. Uncertainty scores are used in a fixed direction (higher means hallucination) and not flipped on the test set. Answer length is a reference. The best mean per column is in \textbf{bold}.}
\label{tab:table_main_fivetimes}
\end{table*}

%% file: table/table_cross_main.tex
\begin{table}[t]
\centering
\begin{tabular}{lccc}
\toprule
Method & ID & CD & $\Delta$  \\
\midrule
SAPLMA & 0.776 & 0.772 & -0.004 \\
MIND & 0.774 & 0.730 & -0.044 \\
MHAD & 0.813 & 0.767 & -0.046 \\
Single (valid) & 0.801 & 0.731 & -0.070 \\
\midrule
FLEET & \textbf{0.826} & \textbf{0.779} & -0.047 \\
\bottomrule
\end{tabular}
\caption{In-dataset (ID) and cross-dataset (CD) AUROC on Qwen2.5-7B, evaluated on PreciseWikiQA. ID uses detectors trained on PreciseWikiQA, while CD reports the average performance of detectors trained on PopQA and TriviaQA. $\Delta$ denotes CD $-$ ID.}
\label{tab:table_cross_main}
\end{table}

%% file: table/app_models.tex
\begin{table*}[t]
\centering
\small
\begin{tabular}{lccccccccc}
\toprule
Model & Params & Layers $L$ & Hidden $d$ & Heads $H$ & KV heads & Head dim & FFN  & Probes $N$ \\
\midrule
Llama-3.1-8B-Instruct    & 8.0B & 32 & 4096 & 32 & 8 & 128 & 14336 &  2,240 \\
Mistral-7B-Instruct-v0.3 & 7.2B & 32 & 4096 & 32 & 8 & 128 & 14336 & 2,240 \\
Qwen2.5-7B-Instruct      & 7.6B & 28 & 3584 & 28 & 4 & 128 & 18944 &  1,736 \\
Qwen2.5-32B-Instruct & 32.8B & 64 & 5120 & 40 & 8 & 128 & 27648 & 5,504 \\
\bottomrule
\end{tabular}
\caption{
Architectures of the LLMs used in our experiments.
All models are dense decoder-only Transformers with grouped-query attention.
$N = 2L(3+H)$ denotes the total number of linear probes trained by FLEET for each model:
one probe for the layer output, attention-block output, FFN output, and each attention-head output at every layer, under two pooling strategies (mean and last token).
}
\label{tab:models}
\end{table*}

%% file: table/app_data_stats.tex
\begin{table}[t]
\centering
\small
\begin{tabular}{llccc}
\toprule
Dataset & Model & Test & Refusals & Halluc. \\
\midrule
PreciseWikiQA & Llama   & 1,063 & 78.7\% & 55.7\% \\
              & Qwen    & 3,988 & 20.2\% & 85.9\% \\
              & Mistral & 4,324 & 13.5\% & 82.1\% \\
              & Qwen-32B & 3,608 & 27.8\% & 75.6\% \\
\midrule
PopQA         & Llama   & 2,693 & 46.1\% & 42.1\% \\
              & Qwen    & 4,245 & 15.1\% & 70.1\% \\
              & Mistral & 4,724 &  5.5\% & 61.0\% \\
\midrule
TriviaQA      & Llama   & 4,455 & 10.9\% & 19.4\% \\
              & Qwen    & 4,973 &  0.5\% & 32.9\% \\
              & Mistral & 4,980 &  0.4\% & 23.6\% \\
\bottomrule
\end{tabular}
\caption{Test sets after excluding refusals. Test: number of labeled answers
out of 5,000 questions; Refusals: share of the 5,000 answers excluded as
refusals; Halluc.: share of hallucinations among the labeled answers.}
\label{tab:data_stats}
\end{table}

%% file: table/table_pca_appendix.tex
\begin{table*}[t]
\centering
\begin{tabular}{llccccccccc}
\toprule
& & \multicolumn{3}{c}{PreciseWikiQA} & \multicolumn{3}{c}{PopQA} & \multicolumn{3}{c}{TriviaQA} \\
\cmidrule(lr){3-5} \cmidrule(lr){6-8} \cmidrule(lr){9-11}
Combiner & PCA & Llama & Qwen & Mistral & Llama & Qwen & Mistral & Llama & Qwen & Mistral \\
\midrule
single & -- & 0.735 & 0.782 & 0.751 & 0.789 & 0.875 & 0.865 & 0.785 & 0.839 & 0.812 \\
 & 128 & 0.735 & \textbf{0.801} & \textbf{0.789} & 0.789 & 0.875 & \textbf{0.880} & \textbf{0.814} & \textbf{0.861} & \textbf{0.824} \\
 & $\Delta$ & +0.000 & +0.019 & +0.038 & +0.000 & +0.000 & +0.015 & +0.029 & +0.022 & +0.012 \\
\midrule
stack & -- & 0.781 & \textbf{0.831} & 0.791 & 0.837 & 0.911 & \textbf{0.896} & 0.829 & 0.870 & 0.843 \\
 & 128 & \textbf{0.785} & 0.826 & \textbf{0.808} & \textbf{0.841} & \textbf{0.912} & 0.894 & \textbf{0.837} & \textbf{0.874} & \textbf{0.844} \\
 & $\Delta$ & +0.004 & -0.005 & +0.017 & +0.004 & +0.002 & -0.003 & +0.008 & +0.004 & +0.001 \\
\bottomrule
\end{tabular}
\caption{Comparison of detection AUROC with and without PCA across nine model--dataset settings. $\Delta$ denotes AUROC with PCA minus AUROC without PCA.} 
\label{tab:table_pca_appendix}
\end{table*}

%% file: table/table_pca_main.tex
\begin{table}[t]
\centering
\setlength{\tabcolsep}{5pt}
\begin{tabular}{lccc}
\toprule
Combiner & No PCA & PCA (128) & $\Delta$ \\
\midrule
Single & 0.804 & 0.819 & +0.015 \\
Stack  & 0.843 & \textbf{0.847} & +0.004 \\
\bottomrule
\end{tabular}
\caption{Effect of PCA on detection AUROC, averaged over nine settings. $\Delta$ denotes PCA minus No PCA.}
\label{tab:pca_main}
\end{table}

%% file: table/table_cross_appendix.tex
\begin{table*}[t]
\centering
\small
\begin{tabular}{llccccccccc}
\toprule
& & \multicolumn{3}{c}{PreciseWikiQA} & \multicolumn{3}{c}{PopQA} & \multicolumn{3}{c}{TriviaQA} \\
\cmidrule(lr){3-5} \cmidrule(lr){6-8} \cmidrule(lr){9-11}
Model & Method & ID & CD & $\Delta$ & ID & CD & $\Delta$ & ID & CD & $\Delta$ \\
\midrule
Llama-3.1-8B & SAPLMA & 0.770 & 0.731 & -0.039 & 0.813 & 0.728 & -0.085 & 0.822 & 0.740 & -0.081 \\
 & MIND & 0.752 & 0.705 & -0.047 & 0.824 & 0.741 & -0.082 & 0.798 & 0.733 & \textbf{-0.065} \\
 & MHAD & 0.778 & 0.748 & -0.030 & 0.840 & 0.738 & -0.103 & \textbf{0.837} & \textbf{0.760} & -0.077 \\
 & Single (valid) & 0.735 & 0.679 & -0.056 & 0.789 & 0.733 & \textbf{-0.056} & 0.814 & 0.653 & -0.161 \\
 & FLEET & \textbf{0.785} & \textbf{0.765} & \textbf{-0.020} & \textbf{0.841} & \textbf{0.758} & -0.083 & \textbf{0.837} & 0.755 & -0.083 \\
\midrule
Qwen2.5-7B & SAPLMA & 0.776 & 0.772 & \textbf{-0.004} & 0.884 & 0.821 & -0.063 & 0.848 & 0.806 & \textbf{-0.042} \\
 & MIND & 0.774 & 0.730 & -0.044 & 0.894 & 0.816 & -0.078 & 0.832 & 0.771 & -0.061 \\
 & MHAD & 0.813 & 0.767 & -0.046 & 0.906 & \textbf{0.844} & -0.062 & 0.862 & 0.807 & -0.055 \\
 & Single (valid) & 0.801 & 0.731 & -0.070 & 0.875 & 0.828 & \textbf{-0.047} & 0.861 & 0.752 & -0.109 \\
 & FLEET & \textbf{0.826} & \textbf{0.779} & -0.047 & \textbf{0.912} & 0.840 & -0.073 & \textbf{0.874} & \textbf{0.815} & -0.058 \\
\midrule
Mistral-7B & SAPLMA & 0.771 & 0.734 & -0.037 & 0.845 & 0.781 & \textbf{-0.064} & 0.822 & 0.764 & \textbf{-0.058} \\
 & MIND & 0.785 & 0.736 & -0.050 & 0.876 & 0.778 & -0.098 & 0.807 & 0.733 & -0.073 \\
 & MHAD & 0.804 & \textbf{0.780} & \textbf{-0.025} & 0.890 & \textbf{0.818} & -0.073 & 0.842 & 0.763 & -0.079 \\
 & Single (valid) & 0.789 & 0.755 & -0.033 & 0.880 & 0.811 & -0.069 & 0.824 & 0.752 & -0.072 \\
 & FLEET & \textbf{0.808} & \textbf{0.780} & -0.029 & \textbf{0.894} & 0.815 & -0.079 & \textbf{0.844} & \textbf{0.785} & -0.059 \\
\bottomrule
\end{tabular}
\caption{In-Dataset (ID) and Cross-Dataset (CD) AUROC for every model and dataset. Each column group fixes the test set to the named dataset: ID is the detector trained on that dataset, and CD is the mean over the detectors trained on the other two datasets. $\Delta$ is CD $-$ ID. Within each model, the best value in each column is in bold (for $\Delta$, the smallest drop).}
\label{tab:table_cross_appendix}
\end{table*}

%% file: table/table_cross_sites.tex
\begin{table*}
\centering
\begin{tabular}{llccc}
\toprule
& & \multicolumn{3}{c}{\makecell{Transfer AUROC \\ (mean over train $\neq$ test)}} \\
\cmidrule(lr){3-5}
& & Llama & Qwen & Mistral \\
\midrule
layer output & single & 0.733 & 0.776 & 0.765 \\
 & ensemble & 0.742 & 0.786 & 0.777 \\
 & $\Delta$ & +0.010 & +0.010 & +0.012 \\
\midrule
attention block & single & 0.717 & 0.779 & 0.762 \\
 & ensemble & 0.743 & 0.813 & 0.778 \\
 & $\Delta$ & +0.027 & +0.034 & +0.017 \\
\midrule
ffn & single & 0.728 & 0.790 & 0.768 \\
 & ensemble & 0.752 & 0.804 & 0.771 \\
 & $\Delta$ & +0.024 & +0.014 & +0.003 \\
\midrule
attention head & single & 0.676 & 0.750 & 0.729 \\
 & ensemble & 0.730 & 0.796 & 0.791 \\
 & $\Delta$ & +0.054 & +0.046 & +0.062 \\
\bottomrule
\end{tabular}
\caption{Single probe versus ensemble within each type of internal representation, evaluated across datasets. Each detector is trained on one dataset and tested on each of the other two, and the AUROC is averaged over the six train--test pairs. Single is the best probe of the type chosen on the validation set; ensemble applies FLEET's selection to the probes of that type only. $\Delta$ is ensemble $-$ single.}
\label{tab:table_cross_sites}
\end{table*}

%% file: custom.bib
@inproceedings{azaria-mitchell-2023-internal,
    title = "The Internal State of an {LLM} Knows When It{'}s Lying",
    author = "Azaria, Amos  and
      Mitchell, Tom",
    booktitle = "Findings of the Association for Computational Linguistics: EMNLP 2023",
    year = "2023",
    url = "https://aclanthology.org/2023.findings-emnlp.68/",
    doi = "10.18653/v1/2023.findings-emnlp.68",
}

@inproceedings{su-etal-2024-unsupervised,
    title = "Unsupervised Real-Time Hallucination Detection based on the Internal States of Large Language Models",
    author = "Su, Weihang  and
      Wang, Changyue  and
      Ai, Qingyao  and
      Hu, Yiran  and
      Wu, Zhijing  and
      Zhou, Yujia  and
      Liu, Yiqun",
    booktitle = "Findings of the Association for Computational Linguistics: ACL 2024",
    year = "2024",
    url = "https://aclanthology.org/2024.findings-acl.854/",
    doi = "10.18653/v1/2024.findings-acl.854",
}

@inproceedings{ijcai2025p929,
  title     = {Detecting Hallucination in Large Language Models Through Deep Internal Representation Analysis},
  author    = {Zhang, Luan and Song, Dandan and Wu, Zhijing and Tian, Yuhang and Zhou, Changzhi and Xu, Jing and Yang, Ziyi and Zhang, Shuhao},
  booktitle = {Proceedings of the 34th International Joint Conference on
               Artificial Intelligence, {IJCAI-25}},
  pages     = {8357--8365},
  year      = {2025},
  month     = {8},
  note      = {Main Track},
  doi       = {10.24963/ijcai.2025/929},
  url       = {https://doi.org/10.24963/ijcai.2025/929},
}

@inproceedings{bang-etal-2025-hallulens,
    title = "{H}allu{L}ens: {LLM} Hallucination Benchmark",
    author = "Bang, Yejin  and
      Ji, Ziwei  and
      Schelten, Alan  and
      Hartshorn, Anthony  and
      Fowler, Tara  and
      Zhang, Cheng  and
      Cancedda, Nicola  and
      Fung, Pascale",
    booktitle = "Proceedings of the 63rd Annual Meeting of the Association for Computational Linguistics (Volume 1: Long Papers)",
    year = "2025",
    url = "https://aclanthology.org/2025.acl-long.1176/",
    pages = "24128--24156",
    ISBN = "979-8-89176-251-0",
}

@inproceedings{joshi-etal-2017-triviaqa,
    title = "{T}rivia{QA}: A Large Scale Distantly Supervised Challenge Dataset for Reading Comprehension",
    author = "Joshi, Mandar  and
      Choi, Eunsol  and
      Weld, Daniel  and
      Zettlemoyer, Luke",
    booktitle = "Proceedings of the 55th Annual Meeting of the Association for Computational Linguistics (Volume 1: Long Papers)",
    year = "2017",
    url = "https://aclanthology.org/P17-1147/",
    doi = "10.18653/v1/P17-1147",
}

@inproceedings{mallen-etal-2023-trust,
    title = "When Not to Trust Language Models: Investigating Effectiveness of Parametric and Non-Parametric Memories",
    author = "Mallen, Alex  and
      Asai, Akari  and
      Zhong, Victor  and
      Das, Rajarshi  and
      Khashabi, Daniel  and
      Hajishirzi, Hannaneh",
    booktitle = "Proceedings of the 61st Annual Meeting of the Association for Computational Linguistics (Volume 1: Long Papers)",
    year = "2023",
    url = "https://aclanthology.org/2023.acl-long.546/",
}

@inproceedings{min-etal-2023-factscore,
    title = "{FA}ct{S}core: Fine-grained Atomic Evaluation of Factual Precision in Long Form Text Generation",
    author = "Min, Sewon  and
      Krishna, Kalpesh  and
      Lyu, Xinxi  and
      Lewis, Mike  and
      Yih, Wen-tau  and
      Koh, Pang  and
      Iyyer, Mohit  and
      Zettlemoyer, Luke  and
      Hajishirzi, Hannaneh",
    booktitle = "Proceedings of the 2023 Conference on Empirical Methods in Natural Language Processing",
    month = dec,
    year = "2023",
    url = "https://aclanthology.org/2023.emnlp-main.741/",
    doi = "10.18653/v1/2023.emnlp-main.741",
    pages = "12076--12100",
}

@inproceedings{manakul-etal-2023-selfcheckgpt,
    title = "{S}elf{C}heck{GPT}: Zero-Resource Black-Box Hallucination Detection for Generative Large Language Models",
    author = "Manakul, Potsawee  and
      Liusie, Adian  and
      Gales, Mark",
    booktitle = "Proceedings of the 2023 Conference on Empirical Methods in Natural Language Processing",
    year = "2023",
    url = "https://aclanthology.org/2023.emnlp-main.557/",
    doi = "10.18653/v1/2023.emnlp-main.557",
}

@article{Farquhar2024,
  author  = {Farquhar, Sebastian and Kossen, Jannik and Kuhn, Lorenz and Gal, Yarin},
  title   = {Detecting hallucinations in large language models using semantic entropy},
  journal = {Nature},
  year    = {2024},
  volume  = {630},
  number  = {8017},
  pages   = {625--630},
  doi     = {10.1038/s41586-024-07421-0},
  url     = {https://doi.org/10.1038/s41586-024-07421-0}
}

@misc{kossen2024semanticentropyprobesrobust,
      title={Semantic Entropy Probes: Robust and Cheap Hallucination Detection in LLMs}, 
      author={Jannik Kossen and Jiatong Han and Muhammed Razzak and Lisa Schut and Shreshth Malik and Yarin Gal},
      year={2024},
      eprint={2406.15927},
      archivePrefix={arXiv},
      primaryClass={cs.CL},
      url={https://arxiv.org/abs/2406.15927}, 
}

@inproceedings{han-etal-2025-simple,
    title = "Simple Factuality Probes Detect Hallucinations in Long-Form Natural Language Generation",
    author = "Han, Jiatong  and
      Band, Neil  and
      Razzak, Muhammed  and
      Kossen, Jannik  and
      Rudner, Tim G. J.  and
      Gal, Yarin",
    booktitle = "Findings of the Association for Computational Linguistics: EMNLP 2025",
    year = "2025",
    url = "https://aclanthology.org/2025.findings-emnlp.880/",
    doi = "10.18653/v1/2025.findings-emnlp.880",
    pages = "16209--16226",
}

@misc{obeso2025realtimedetectionhallucinatedentities,
    title={Real-Time Detection of Hallucinated Entities in Long-Form Generation}, 
    author={Oscar Obeso and Andy Arditi and Javier Ferrando and Joshua Freeman and Cameron Holmes and Neel Nanda},
    year={2025},
    eprint={2509.03531},
    archivePrefix={arXiv},
    primaryClass={cs.CL},
    url={https://arxiv.org/abs/2509.03531}, 
}

@inproceedings{
siu2026steeringsafety,
title={SteeringSafety: Benchmarking Representation Steering in {LLM}s Across Safety Perspectives},
author={Vincent Siu and Nicholas Crispino and David Park and Nathan W. Henry and Zhun Wang and Yang Liu and Dawn Song and Chenguang Wang},
booktitle={Proceedings of the 43rd International Conference on Machine Learning},
year={2026},
url={https://openreview.net/forum?id=MPvCuDbTxV}
}

@article{kadavath2022language,
  title={Language models (mostly) know what they know},
  author={Kadavath, Saurav and Conerly, Tom and Askell, Amanda and Henighan, Tom and Drain, Dawn and Perez, Ethan and Schiefer, Nicholas and Hatfield-Dodds, Zac and DasSarma, Nova and Tran-Johnson, Eli and others},
  journal={arXiv preprint arXiv:2207.05221},
  year={2022}
}

@inproceedings{wiseman-etal-2017-challenges,
    title = "Challenges in Data-to-Document Generation",
    author = "Wiseman, Sam  and
      Shieber, Stuart  and
      Rush, Alexander",
    booktitle = "Proceedings of the 2017 Conference on Empirical Methods in Natural Language Processing",
    year = "2017",
    url = "https://aclanthology.org/D17-1239/",
    doi = "10.18653/v1/D17-1239",
    pages = "2253--2263",
}

@article{nakano2021webgpt,
  title={Webgpt: Browser-assisted question-answering with human feedback},
  author={Nakano, Reiichiro and Hilton, Jacob and Balaji, Suchir and Wu, Jeff and Ouyang, Long and Kim, Christina and Hesse, Christopher and Jain, Shantanu and Kosaraju, Vineet and Saunders, William and others},
  journal={arXiv preprint arXiv:2112.09332},
  year={2021}
}

@article{huang2025survey,
  title={A survey on hallucination in large language models: Principles, taxonomy, challenges, and open questions},
  author={Huang, Lei and Yu, Weijiang and Ma, Weitao and Zhong, Weihong and Feng, Zhangyin and Wang, Haotian and Chen, Qianglong and Peng, Weihua and Feng, Xiaocheng and Qin, Bing and others},
  journal={ACM transactions on information systems},
  volume={43},
  number={2},
  pages={1--55},
  year={2025},
}

@article{alansari2026large,
  title={Large language models hallucination: A comprehensive survey},
  author={Alansari, Aisha and Luqman, Hamzah},
  journal={Computer Science Review},
  volume={61},
  pages={100970},
  year={2026},
}

@inproceedings{xiao-wang-2021-hallucination,
    title = "On Hallucination and Predictive Uncertainty in Conditional Language Generation",
    author = "Xiao, Yijun  and
      Wang, William Yang",
    booktitle = "Proceedings of the 16th Conference of the {E}uropean Chapter of the {A}ssociation for {C}omputational {L}inguistics: Main Volume",
    year = "2021",
    url = "https://aclanthology.org/2021.eacl-main.236/",
    doi = "10.18653/v1/2021.eacl-main.236",
    pages = "2734--2744",
}

@inproceedings{
malinin2021uncertainty,
title={Uncertainty Estimation in Autoregressive Structured Prediction},
author={Andrey Malinin and Mark Gales},
booktitle={Proceedings of the 9th International Conference on Learning Representations},
year={2021},
url={https://openreview.net/forum?id=jN5y-zb5Q7m}
}
